\documentclass{article} 
\usepackage{iclr2027_conference,times}

\usepackage{amsmath,amsfonts,bm}

\def\eqref#1{equation~\ref{#1}}

\def\1{\bm{1}}

\DeclareMathAlphabet{\mathsfit}{\encodingdefault}{\sfdefault}{m}{sl}
\SetMathAlphabet{\mathsfit}{bold}{\encodingdefault}{\sfdefault}{bx}{n}

\usepackage{amssymb}
\usepackage{booktabs}
\usepackage{colortbl}
\usepackage[hidelinks]{hyperref}
\usepackage{multirow}
\usepackage{pgfplots}
\pgfplotsset{compat=1.18}
\usepackage{subcaption}
\usepackage{tikz}
\usepackage{url}
\usepackage{wrapfig}
\usepackage{xcolor}

\usetikzlibrary{arrows.meta,positioning,shapes.geometric,shapes.symbols,fit,calc,backgrounds,shadows}

\title{Semantics from Structure: Unsupervised \\ Representation Learning from Multi-View \\ Images via Distillation with Feature Fields}

\author{Jordan A.~James$^{1}$, Wongi Park$^{2,*}$, Heather K.~Manching$^{3}$, \\
\bfseries Amanda M.~Hulse-Kemp$^{3,4}$, and William J.~Beksi$^{5}$ \\[2pt]
$^{1}$The University of Texas at Arlington \quad
$^{2}$Ajou University \quad
$^{3}$North Carolina State University \\
$^{4}$USDA Agricultural Research Service \quad
$^{5}$The University of Texas at Dallas \\
\texttt{\{jaj9608,wxp7855\}@mavs.uta.edu}, \texttt{hkmanchi@ncsu.edu}, \\
\texttt{amanda.hulse-kemp@usda.gov}, \texttt{william.beksi@utdallas.edu}}

\makeatletter
\newcommand{\affilnote}[1]{%
  \begingroup
  \def\@thefnmark{}%
  \long\def\@makefntext##1{\noindent##1}%
  \H@@footnotetext{#1}
  \endgroup}
\makeatother

\iclrfinalcopy 

\begin{document}

\maketitle

\fancyhead{}
\renewcommand{\headrulewidth}{0pt}

\affilnote{$^{*}$Work conducted during an exchange semester at The University
of Texas at Arlington.}

\begin{abstract}
Unsupervised representation learning typically relies on heavy data augmentation
and massive datasets. Reducing these dependencies is necessary for applications
in domains where large-scale data collection is impractical. To this end, we
introduce Semantics from Structure, a novel paradigm for unsupervised
representation learning from multi-view observations that leverages 3D geometry
to learn robust visual representations from limited data. Central to our
methodology is Distillation with Feature Fields, which performs bidirectional
distillation between a radiance field and a randomly initialized image encoder.
We show that our framework successfully learns multi-view consistent semantic
representations from a small collection of images without any augmentation or
momentum encoders. The learned representations achieve strong downstream
performance on 2D and 3D multi-view segmentation across a variety of scenes with
no additional fine-tuning. Our approach demonstrates that learning from
structural priors yields robust representations with drastically reduced data
requirements.
\end{abstract}

\section{Introduction}
\label{sec:introduction}

Visual representation learning is a key challenge in computer
vision~\citep{wiskott2002slow,hinton2006fast}, as it enhances the performance
and efficiency of downstream tasks~\citep{oquab2014learning}. Although
self-supervised methods have made tremendous progress by discovering structure
in unlabeled data~\citep{caron2021emerging}, the prevailing methods heavily rely
on extensive image datasets, sophisticated architectures, and aggressive data
augmentation to encourage invariance. While these techniques are highly
effective, they often ignore the underlying physical reality that images are 2D
projections of the 3D world. Consequently, representations learned solely from
2D can lack multi-view consistency and break under view-dependent occlusions,
especially in video data where camera motion naturally provides multi-view cues.

Visual representation learning approaches that follow the Joint-Embedding
Predictive Architecture (JEPA)~\citep{lecun2022path,assran2023self} paradigm
exploit the natural progression of frames throughout videos to learn robust
representations. Although effective, these methods remain dependent on huge
video datasets and intricate training frameworks. For data-abundant tasks, these
techniques prevail. However, they struggle to generalize to tasks with scarce
data such as high-throughput phenotyping in
agriculture~\citep{yin2025foundation}. Agriculture poses a unique challenge as
collecting data for phenotyping requires specific seasons and plant
maintenance~\citep{miftahushudur2025survey}. Other domains, such as deep-sea and
deep-space exploration, face similar scarcity issues since data collection
requires extremely expensive and specialized equipment.

\begin{figure*}
\centering
\makebox[\textwidth][c]{%
  \resizebox{\textwidth}{!}{%
    \input{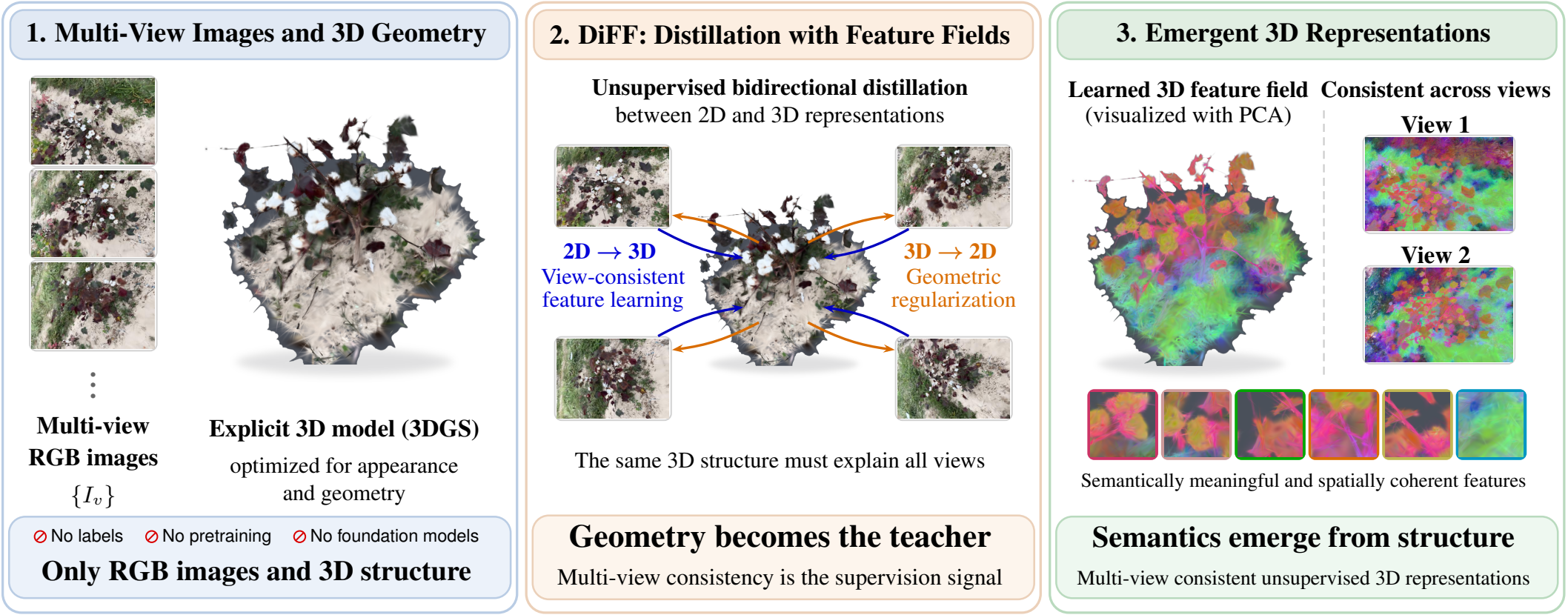}%
  }%
}%
\caption{SfS provides emergent semantic representations from multi-view geometry
as follows: 1. explicit 3D models optimized for photometric appearance and
geometry; 2. unsupervised bidirectional distillation that transfers multi-view
geometric constraints between 3D and 2D representations; 3. discovered 3D latent
feature fields, visualized via PCA, revealing multi-view consistent semantics
directly from scene geometry without pretrained foundation models or labels.}
\label{fig:teaser_overview}
\end{figure*}

To address these limitations, we introduce Semantics from Structure (SfS). SfS
employs multi-view 3D geometry as a natural constraint for unsupervised
representation learning from multi-view images
(Figure~\ref{fig:teaser_overview}). By explicitly modeling the 3D scene, SfS
naturally enforces multi-view consistency without needing artificial
augmentations. Core to this framework is Distillation with Feature Fields
(DiFF). DiFF optimizes a feature field, represented as latent 3D Gaussian
splatting (3DGS), alongside a randomly initialized 2D image encoder. Through a
process of bidirectional distillation, the 3D scene distills stable,
view-consistent semantic features that bootstrap the 2D encoder, which in turn
provides high-dimensional descriptors to the feature field. By leveraging the
correspondence between the static scene geometry and the true image observation,
we disambiguate the learning objective, resulting in strong visual
representations for downstream tasks with limited data. 

We show that DiFF successfully learns robust, multi-view consistent semantic
representations from a limited collection of images, completely avoiding the
data augmentation or momentum encoders typical of prior self-supervised methods.
We evaluate DiFF on 2D and 3D multi-view segmentation across various scenes,
demonstrating excellent performance and validating the efficacy of leveraging 3D
structure for unsupervised learning. In summary, our contributions are as
follows.
\begin{itemize}
  \item We introduce a novel multi-view image representation learning paradigm
  that harnesses multi-view 3D geometry as a natural constraint.
  \item We propose a bidirectional distillation framework whereby the 3D scene
  distills view-consistent semantic features that bootstrap the 2D encoder,
  which in turn provides high-dimensional descriptors to the feature field.
  \item We design a spatio-semantic $k$-nearest-neighbor (KNN) smoothness loss
  to regularize and enforce a smoothness prior on the learned feature field by
  ensuring that the high-dimensional semantic features of points physically
  close in 3D space are highly similar.
\end{itemize}
The source code and multimedia associated with this project will be released
after publication.

\section{Related Work}
\label{sec:related_work}

\textbf{Unsupervised Representation Learning.} The goal of unsupervised visual
representation learning is to extract meaningful semantic features without
manual annotations. Joint-Embedding Architectures (JEAs)~\citep{lecun2022path}
learn to produce similar embeddings for compatible inputs, typically generated
via hand-crafted data augmentations~\citep{chen2020simple}. A primary challenge
with JEAs is representation collapse, wherein the encoder learns to output a
constant representation regardless of the input. Preceding work mitigated this
by explicitly pushing apart negative examples using contrastive
losses~\citep{bromley1993signature,he2020momentum}, or by applying
non-contrastive penalties that minimize informational
redundancy~\citep{bardes2021vicreg,zbontar2021barlow} and maximize entropy via
clustering~\citep{assran2021semi,assran2022masked}. Alternatively, methods such
as BYOL~\citep{grill2020bootstrap}, SimSiam~\citep{chen2021exploring}, and
DINO~\citep{caron2021emerging,oquab2023dinov2,simeoni2025dinov3} avoid collapse
using asymmetric architectural designs, a strategy later adapted for masked
modeling by iBOT~\citep{zhou2021ibot} and extended to 3D distillation by
Pri3D~\citep{hou2021pri3d}. 

Conversely, generative approaches such as MAE~\citep{he2022masked} avoid
collapse by reconstructing raw pixels from masked inputs, which
CroCo~\citep{weinzaepfel2022croco} extends to multi-view image pairs via
cross-view completion. JEPAs~\citep{lecun2022path,assran2023self} bridge these
paradigms by applying the masked prediction task strictly in the embedding
space. Although JEPAs seek predictive rather than purely invariant
representations, they share the collapse risks of standard JEAs and rely on the
same asymmetric encoder designs to prevent it. This predictive framework
naturally extends to spatiotemporal data with models such as
V-JEPA~\citep{bardes2024revisiting}, which learns by predicting the abstract
representations of masked video tubes. By operating entirely in the embedding
space, JEA and JEPA models efficiently capture complex appearance and motion
features without the severe computational overhead of pixel-level decoding.

\textbf{Novel View Synthesis and 3D Gaussian Splatting.} Neural Radiance Fields
(NeRFs)~\citep{mildenhall2022nerf} pioneered high-fidelity novel view synthesis
by implicitly modeling scenes as continuous volumetric functions, mapping 3D
points and viewing directions to density and color with multilayer perceptrons.
3DGS~\citep{kerbl20233d} has emerged as an efficient alternative, explicitly
representing scenes with anisotropic 3D Gaussians and utilizing a fast
tile-based rasterizer. Techniques based on 3DGS have surged in popularity due to
its computational efficiency, fast training, and discrete geometric primitives.
While 3DGS achieves real-time rendering and state-of-the-art visual quality, it
primarily models appearance and geometry, lacking inherent semantic
understanding.

\textbf{Semantic Feature Fields.} To bridge 3D geometry and semantics, several
approaches distill powerful pretrained 2D foundation models into 3D
representations. Distilled Feature Fields~\citep{kobayashi2022decomposing} and
LERF~\citep{kerr2023lerf} distill CLIP~\citep{radford2021learning} features into
a semantic NeRF representation for open-vocabulary querying.
LangSplat~\citep{qin2024langsplat} and N2F2~\citep{bhalgat2024n2f2} extend this
to 3DGS, achieving real-time open-vocabulary segmentation and language
grounding. Similarly, N3F~\citep{tschernezki2022neural} distills DINO features
into a feature field for querying objects. Frameworks such as
Feature 3DGS~\citep{zhou2024feature}, SAGA~\citep{cen2025segment}, and
SplatFill~\citep{dahaghin2026splatfill} distill instance masks from
SAM~\citep{kirillov2023segment} into a 3DGS-based feature field.
Complementarily, FiT3D~\citep{yue2024improving} exploits 3DGS to enable 3D-aware
adaptation of 2D foundation models.

FruitNeRF~\citep{meyer2024fruitnerf} and Wheat3DGS~\citep{zhang2025wheat3dgs}
demonstrate promising results towards applying feature fields to agricultural
settings. Nonetheless, these methods are fundamentally supervised by foundation
models that require large-scale pretraining. Early
works~\citep{florence2018dense} utilized 3D reconstructions for contrastive
learning, while others have explored self-supervised object
segmentation~\citep{fan2022nerf} and weakly supervised 3D scene
segmentation~\citep{liu2023weakly,castillo2024contrastive}. Yet, these
approaches still require pseudo-labels or simple scenes containing a single
dominant object. Our work diverges significantly. We explore a fully
unsupervised setting where both the 3D feature field and the 2D encoder are
trained from scratch without any pretrained foundation models, relying strictly
on the structure of the scene to learn robust semantic representations.

\section{Methodology}
\label{sec:methodology}

\begin{figure}
\centering
\resizebox{\linewidth}{!}{
\input{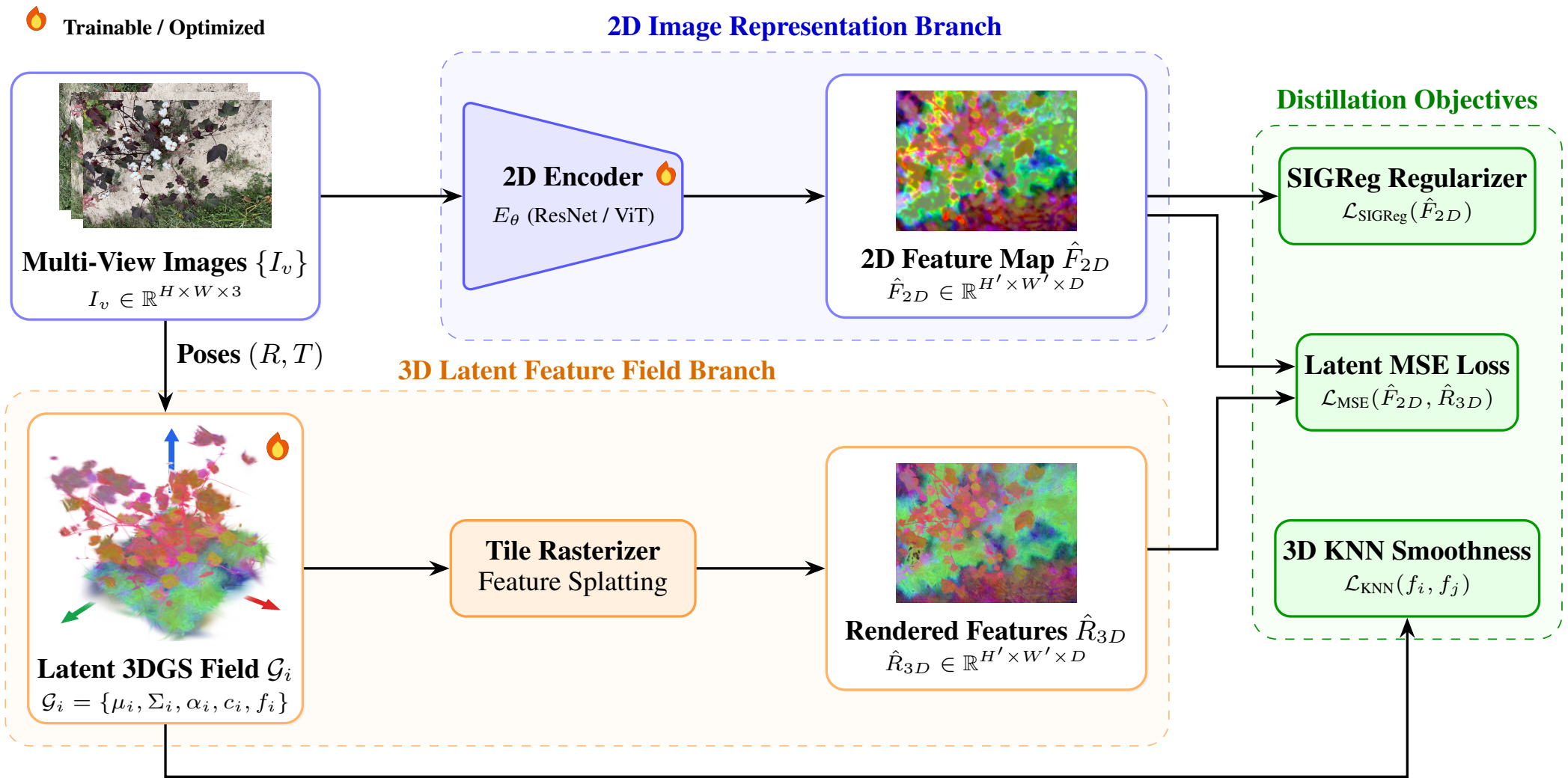}%
}
\caption{An overview of the DiFF framework. Input multi-view images are
processed simultaneously by a 2D image encoder $E_\theta$ and a latent 3DGS
field $\mathcal{G}_i$. Bidirectional feature distillation is guided by latent
MSE matching ($\mathcal{L}_{\text{MSE}}$), SIGReg isotropic Gaussian
regularization ($\mathcal{L}_{\text{SIGReg}}$) to prevent low-rank collapse, and
3D KNN spatio-semantic smoothness ($\mathcal{L}_{\text{KNN}}$).}
\label{fig:diff_framework}
\end{figure}

DiFF is a cross-modality JEA that unifies 2D and 3D representations. It
simultaneously learns a 3D semantic feature field and a 2D image encoder without
any labels or pretrained weights. We build on 3DGS, which represents the scene
with a set of 3D Gaussians characterized by means, scales, rotations, opacities,
and colors. To enable semantic learning, we create a feature field using an
adapted latent 3DGS~\citep{zhou2025latent}, where each Gaussian is augmented
with a high-dimensional semantic feature vector. Figure~\ref{fig:diff_framework}
illustrates the overall architecture of DiFF.

\subsection{Latent 3D Gaussian Splatting}
\label{subsec:latent_3d_gaussian_splatting}

In contrast to traditional latent 3DGS, which optimizes a latent 3D
representation given a pretrained image encoder, our method learns a semantic
latent space directly from the multi-view 3D geometry of the scene. The training
pipeline consists of two sequential phases. First, camera extrinsics are
obtained via COLMAP~\citep{schonberger2016structure} and a standard 3DGS is
trained using photometric loss to capture the scene's geometry and appearance.
Specifically, the scene is represented by a set of anisotropic 3D Gaussians
$\mathcal{G}_i = \{\mu_i, \Sigma_i, \alpha_i, c_i, f_i\}$, where $\mu_i \in
\mathbb{R}^3$ denotes the 3D position, $\Sigma_i \in \mathbb{S}_+^3$ is the 3D
covariance matrix parameterized by a scale $s_i \in \mathbb{R}^3$ and a unit
rotation quaternion $q_i \in \mathbb{H}$, $\alpha_i \in [0, 1]$ is the opacity,
$c_i \in \mathbb{R}^3$ represents color appearance in RGB, and $f_i \in
\mathbb{R}^D$ is the latent semantic feature vector of dimension $D$.

Once the geometry is stable, we freeze the geometric parameters $(\mu_i,
\Sigma_i, \alpha_i)$ and colors $c_i$, and optimize the latent semantic features
$f_i$ alongside a randomly initialized 2D image encoder $E_{\theta}$. During
this latent training phase, we project and render the 3D Gaussian features to 2D
via tile-based volume rendering,
\begin{equation}
  R_{3D}(x) = \sum_{i \in \mathcal{N}} f_i \alpha_i^\prime \prod_{j=1}^{i-1} (1 - \alpha_j^\prime),
\end{equation}
where $\alpha_i^\prime = \alpha_i \exp\left(-\frac{1}{2} (x - \mu_i^{2D})^\top
\Sigma_{i,2D}^{-1} (x - \mu_i^{2D})\right)$ represents the evaluated 2D opacity
at pixel coordinate $x$, $\mu_i^{2D}$ and $\Sigma_{i,2D}$ are the projected 2D
center and covariance matrix, and $\mathcal{N}$ is the depth-ordered set of
Gaussians overlapping pixel $x$. Simultaneously, the 2D image encoder
$E_{\theta}$ processes the normalized input image $I \in \mathbb{R}^{H \times W
\times 3}$ to yield a 2D feature map $F_{2D} = E_{\theta}(I) \in
\mathbb{R}^{H^\prime \times W^\prime \times D}$. To handle different encoder
architectures, the backbone features are extracted, interpolated to a stride of
8, and mapped to latent dimension $D$ using a single-layer feed-forward
projection head.


\subsection{Loss Formulations for Latent Training}
\label{subsec:loss_formulations_for_latent_training}

Latent training relies on three core loss functions to ensure the learned
representations are consistent, well-distributed, and spatially coherent. The
total latent objective is formulated as
\begin{equation}
  \mathcal{L}_{\text{total}} = \mathcal{L}_{\text{MSE}} + \lambda_{\text{SIGReg}} \mathcal{L}_{\text{SIGReg}} + \lambda_{\text{KNN}} \mathcal{L}_{\text{KNN}},
\end{equation}
where the loss balancing parameters $\lambda_{\text{SIGReg}}$ and
$\lambda_{\text{KNN}}$ are specified in
Appendix~\ref{subsec:implementation_details}.

\textbf{Latent MSE Loss.} We minimize the squared L2 distance between the
normalized 2D encoder features and the normalized rendered 3D Gaussian features.
The loss is formulated as
\begin{equation}
  \mathcal{L}_{\text{MSE}} = \frac{1}{H^\prime W^\prime} \sum_{x} \| \hat{F}_{2D}(x) - \hat{R}_{3D}(x) \|_2^2,  
\end{equation}
where $\hat{F}_{2D}(x)$ and $\hat{R}_{3D}(x)$ denote the L2-normalized feature
vectors at pixel location $x$.

\textbf{Sketch Isotropic Gaussian Regularizer (SIGReg).} To prevent feature
collapse and enforce an isotropic Gaussian distribution across projected
dimensions, we adopt SIGReg~\citep{balestriero2025lejepa} for the image encoder.
Specifically, we evaluate the Epps--Pulley test statistic~\citep{epps1983test}
\begin{equation}
  \mathcal{L}_{\text{SIGReg}} = \frac{1}{P} \sum_{p=1}^P \int_t \left| \mathbb{E}[e^{it (X_p \cdot a_p)}] - \phi(t) \right|^2 w(t) dt,
\end{equation}
where $X_p$ represents a sampled subset of active pixel feature vectors, $a_p =
A_{:,p} / \|A_{:,p}\|_2$ are unit random projections, $\phi(t) = \exp(-t^2/2)$
is the characteristic function of a standard normal distribution, and the
integral is evaluated numerically over a 1D evaluation grid using a weighted
integration window $w(t)$. 

\textbf{Spatio-Semantic KNN Smoothness Loss.} We introduce a regularization term
on the feature field to enforce a smoothness prior across the 3D space. The 3D
feature field is regularized by explicitly encouraging spatial neighbors in 3D
coordinate space to share similar semantic descriptors. Concretely, 
\begin{equation}
  \mathcal{L}_{\text{KNN}} = \frac{1}{|S| k} \sum_{i \in S} \sum_{j \in \mathcal{N}_k(i)} \| \hat{f}_i - \hat{f}_j \|_2^2,
\end{equation}
where $S$ is a sampled subset of Gaussian points, $\mathcal{N}_k(i)$ represents
the $k$ nearest neighbors of Gaussian $i$ in 3D coordinate space under Euclidean
distance $\| \mu_i - \mu_j \|_2$, and $\hat{f}_i$ is the L2-normalized Gaussian
feature vector.

\subsection{Representation Collapse Dynamics}
\label{subsec:representation_collapse_dynamics}

The primary vulnerability in self-supervised visual representation learning is
\textit{representation collapse}, in which a model outputs constant descriptors
to minimize distance-based objectives. Standard 2D self-supervised
frameworks~\citep{grill2020bootstrap,caron2021emerging,assran2022masked} require
heuristic architectural mechanisms such as asymmetric predictor heads,
stop-gradient operations, and momentum encoders to avoid collapse
when optimizing distance functions such as MSE.

In our framework, the multi-view rendering constraint couples 2D features to a
latent 3D Gaussian field, anchoring representations to physical coordinates
$\mu_i \in \mathbb{R}^3$. While a constant field ($f_i = c, F_{2D}(x) = c$) is
algebraically a trivial global minimum for normalized $\mathcal{L}_{\text{MSE}}$
and $\mathcal{L}_{\text{KNN}}$, the 3D field ensures that any non-trivial
features learned by the encoder must strictly satisfy 3D geometric and
multi-view consistency across camera viewpoints, translations, and occlusions.

However, geometric rendering alone does not prevent representation collapse. In
practice, optimizing solely under $\mathcal{L}_{\text{MSE}}$ leads the 2D
encoder to suffer dimensional collapse, compressing representations onto a
low-rank subspace with limited semantic discriminability
(Appendix~\ref{subsec:representation_collapse_and_objective_minimalism},
Table~\ref{tab:sigreg_ablation}). To rule out both trivial point collapse and
low-rank dimensional collapse, we incorporate the statistical regularizer
$\mathcal{L}_{\text{SIGReg}}$. By penalizing deviations from an isotropic
Gaussian distribution, $\mathcal{L}_{\text{SIGReg}}$ enforces variance across
all latent dimensions. This provides a principled statistical barrier against
collapse, eliminating the need for architectural heuristics.



\section{Downstream Tasks}
\label{sec:downstream_tasks}

The 2D and 3D representations learned by DiFF can be directly applied to various
multi-view segmentation tasks without additional fine-tuning. We cluster
(0-shot) or classify (1-shot) the learned latent features to segment objects
from novel views.

\textbf{0-Shot 3D Unsupervised Clustering.} We directly apply the normalized
semantic features as a descriptor for each 3D Gaussian. The descriptors are
clustered using k-means into eight semantic categories based on Euclidean
distance. The cluster assignments are mapped to one-hot vectors $C_i \in \{0,
1\}^k$ and rendered via volume rasterization to generate 2D multi-class
probability maps, followed by argmax label selection and morphological
post-processing. The predicted masks are matched to ground truth via the
Hungarian algorithm using intersection over union (IoU) as the assignment cost.

\textbf{1-Shot 3D Classifier Rendering.} Given a single annotated support view
$I_{\text{supp}}$ with foreground mask $M_{\text{supp}}$, we extract normalized
2D features $F_{2D}^{\text{supp}}$ using the 2D encoder. The mask
$M_{\text{supp}}$ is downsampled to a stride of 8 to match the resolution of the
feature map, yielding positive and negative feature descriptors. We fit a
balanced logistic regression classifier on the positive and negative samples to
obtain classifier weight $W \in \mathbb{R}^D$ and bias $b \in \mathbb{R}$. For
every 3D Gaussian $i$, we compute the decision logit $z_i = \hat{f}_i \cdot W +
b$ and 3D probability score $p_i = \sigma(z_i) = \frac{1}{1 + e^{-z_i}}$. We
apply DBSCAN~\citep{ester1996density} to filter noise and remove spatial
outliers. The 3D probability scores $p_i$ are rendered to 2D test views and
thresholded to obtain binary masks.

\textbf{1-Shot 2D Linear Probing.} We fit a classifier $(W, b)$ on the support
view identically to the 1-shot 3D method. For a novel test view
$I_{\text{test}}$, the 2D feature map $F_{2D}^{\text{test}}$ is generated
directly by the 2D encoder. Following standard self-supervised linear probing
protocols, features can be extracted either from the projection head or directly
from the pre-projection backbone features at stride 8 (for ResNet50), enabling
direct comparison against frozen pretrained encoders that lack a 16D projection
head. The decision boundary is applied in 2D, $z(x) =
\hat{F}_{2D}^{\text{test}}(x) \cdot W + b$, and the score map $p(x) =
\sigma(z(x))$ is upscaled to the resolution of the input image via bilinear
interpolation and thresholded to yield semantic segmentation masks.

\section{Experimental Results}
\label{sec:experimental_results}


To evaluate the effectiveness of DiFF, we performed comprehensive experiments
across disparate scene types. First, we outline our evaluation protocol and the
datasets (Section~\ref{subsec:datasets_and_evaluation_benchmarks}). Next, we
report quantitative comparisons on the datasets
(Section~\ref{subsec:quantitative_results}), examine the cross-scene and
cross-dataset generalization (Section~\ref{sec:cross-scene_generalization}),
evaluate multi-view feature consistency via cycle drift analysis
(Section~\ref{sec:multi-view_feature_consistency}), and showcase qualitative
segmentation overlays across challenging scenes
(Section~\ref{sec:qualitative_results}). Finally, we present extensive ablation
studies (Section~\ref{sec:ablations}) to examine spatial regularization,
training dynamics, and network backbones.

\subsection{Datasets and Evaluation Benchmarks}
\label{subsec:datasets_and_evaluation_benchmarks}

To evaluate the generalization, multi-view consistency, and semantic
segmentation capabilities of our unsupervised representations, we conducted
experiments on two heterogeneous 3D multi-view benchmark datasets captured in
distinct agricultural domains.


\textbf{Wheat3DGS~\citep{zhang2025wheat3dgs} Dataset.} Wheat3DGS is a
field-based agricultural dataset captured in seven experimental wheat plot
environments, in which each row corresponds to a different wheat genotype. It
poses severe challenges due to intricate canopy geometry, dense foliage
occlusions, fine-grained plant structures, and natural lighting variations. The
evaluation metrics used include IoU (\%), precision (\%), recall (\%), and F1
score (\%).

\textbf{3DCotton~\citep{almuzaddid2026cropnerf,mavmatrix/dataset.2026.02.044}
Dataset.} The 3DCotton dataset features high-resolution multi-view imagery and
3D reconstructions of cotton crops in the field. It provides SAM masks for
cotton boll segmentation for all images in each scene. For the experiments, we
utilized the plant\_1 scene, consisting of 218 frames, to evaluate our
unsupervised feature field distillation on intricate vegetative plant organs
with fine-grained spatial distributions. Following standard practice, every
eighth frame was held out for validation. We evaluated the quality of the cotton
boll segmentation using IoU.

\subsection{Quantitative Results}
\label{subsec:quantitative_results}
\begin{table}
  \centering
  \small
  \caption{Multi-view segmentation on the Wheat3DGS dataset. Subscripts indicate
  backbone initialization ($\text{IN} = \text{ImageNet}$). Unidirectional
  baselines (DINO-GS, ImageNet-GS) distill Layer~2 (512D, stride~8) features
  from frozen encoders. All methods use external data except where marked with
  $^{\dagger}$.}
  \label{tab:wheat3dgs_results}
  \vspace{4pt}
  \setlength{\tabcolsep}{7.5pt}
  \begin{tabular}{llcccc} 
      \toprule
      Method & Setting & IoU (\%) & Prec. (\%) & Rec. (\%) & F1 (\%)\\
      \midrule
      FruitNeRF            & \multirow{2}{*}{Default} & 34.0 & \cellcolor{red!15}\textbf{95.0} & 35.0 & 50.0 \\
      Wheat3DGS            &                          & 50.0 & 81.0 & 57.0 & 67.0 \\
      \midrule
      DINO-GS (Frozen)     & \multirow{5}{*}{0-Shot 3D} & 33.3 & 56.2 & 44.9 & 49.3 \\
      ImageNet-GS (Frozen) &                            & 36.0 & 61.8 & 47.3 & 51.9 \\
      DiFF$^{\dagger}$     &                            & 30.8 & 57.1 & 47.0 & 46.9 \\
      DiFF$_{\text{DINO}}$ &                            & 37.5 & 71.0 & 43.4 & 53.6 \\
      DiFF$_{\text{IN}}$   &                            & 38.4 & 69.2 & 45.2 & 54.1 \\
      \midrule
      ImageNet-GS (Frozen) & \multirow{5}{*}{1-Shot 3D} & 37.7 & 78.4 & 41.5 & 54.0 \\
      DINO-GS (Frozen)     &                            & 39.6 & 73.1 & 45.6 & 55.9 \\
      DiFF$^{\dagger}$     &                            & 40.2 & 57.8 & 58.2 & 56.8 \\
      DiFF$_{\text{DINO}}$ &                            & 45.7 & 66.2 & 59.2 & 62.2 \\
      DiFF$_{\text{IN}}$   &                            & 46.9 & 68.2 & 59.5 & 63.2 \\
      \midrule
      LeJEPA$^{\dagger}$   & \multirow{4}{*}{1-Shot 2D (proj.)}  & 17.6 & 29.8 & 33.9 & 29.3 \\
      DiFF$^{\dagger}$     &                                   & 46.3 & 58.5 & 68.5 & 62.7 \\
      DiFF$_{\text{DINO}}$ &                                   & 52.4 & 65.1 & 71.7 & 68.0 \\
      DiFF$_{\text{IN}}$   &                                   & 53.5 & 65.9 & 72.2 & 68.6 \\
      \midrule
      LeJEPA$^{\dagger}$   & \multirow{6}{*}{1-Shot 2D (enc.)} & 46.7 & 61.9 & 64.8 & 63.2 \\
      DiFF$^{\dagger}$     &                                   & 54.6 & 68.0 & 73.4 & 70.4 \\
      DINO-R50 (Frozen)    &                                   & 56.7 & 71.0 & 72.6 & 71.7 \\
      ImageNet-R50 (Frozen)&                                   & 58.2 & 71.0 & 75.3 & 73.0 \\
      DiFF$_{\text{DINO}}$ &                                   & 59.7 & 72.0 & \cellcolor{red!15}\textbf{77.1} & 74.3 \\
      DiFF$_{\text{IN}}$   &                                   & \cellcolor{red!15}\textbf{60.2} & 72.8 & 77.0 & \cellcolor{red!15}\textbf{74.6} \\
      \bottomrule
  \end{tabular}
\end{table}

We assessed DiFF on multi-view segmentation tasks to demonstrate the efficacy of
its unsupervised representations. The results on the Wheat3DGS dataset are shown
in Table~\ref{tab:wheat3dgs_results}. DiFF demonstrates strong capability in
few-shot settings. In 1-shot 3D and 2D settings, our from-scratch
DiFF$^{\dagger}$ model outperforms the supervised baseline
FruitNeRF~\citep{meyer2024fruitnerf} in both IoU and F1 score, and in 1-shot 3D
it also surpasses unidirectional feature-field distillation from frozen
DINO~\citep{caron2021emerging} (DINO-GS) and frozen
ImageNet~\citep{deng2009imagenet} (ImageNet-GS) encoders. Whereas unidirectional
distillation passively averages view-inconsistent 2D features through a linear
projection layer, bidirectional distillation jointly aligns the 2D encoder and
3D Gaussians in a shared latent space. Importantly, when training ResNet50 on
the same scenes using LeJEPA~\citep{balestriero2025lejepa}, probing its 16D
projection head yields only 17.6\% IoU due to severe data scarcity,
demonstrating that 2D data augmentation alone cannot resolve viewpoint
ambiguities.

When probing the pre-projection encoder features directly in the 1-shot 2D
setting, our from-scratch DiFF significantly improves segmentation accuracy
compared to probing the projection head, outperforms the direct probe of the
from-scratch LeJEPA by $7.9$ percentage points in IoU, and surpasses the
supervised Wheat3DGS~\citep{zhang2025wheat3dgs} baseline by $4.6$ percentage
points without external pretraining. Even in the 0-shot unsupervised clustering
setting, DiFF maintains competitive performance, demonstrating that the
distilled feature fields capture inherent semantic boundaries within complex
natural scenes. Furthermore, applying DiFF to adapt pretrained representations
consistently improves both 3D and 2D performance over frozen baselines: in
1-shot 3D, DiFF$_{\text{DINO}}$ and DiFF$_{\text{IN}}$ improve over DINO-GS and
ImageNet-GS by $6.1$ and $9.2$ percentage points in IoU, respectively. When
directly probing the backbone features in the 1-shot 2D setting, they improve
over their frozen counterparts by $3.0$ and $2.0$ percentage points in IoU,
achieving state-of-the-art performance. Additional feature-level ablations and
per-plot breakdowns are provided in
Appendix~\ref{subsec:unidirectional_vs_bidirectional}.

\subsection{Cross-Scene and Cross-Dataset Generalization}
\label{sec:cross-scene_generalization}

\begin{table}
  \begin{minipage}[t]{0.48\textwidth}
    \centering
    \caption{Cross-scene 1-shot transfer evaluation on the Wheat3DGS dataset. The
    ResNet50 encoder is trained on \texttt{plot\_461} and evaluated on unseen
    target plots. Retention (Ret.) represents the percentage of intra-scene 1-shot
    IoU preserved.}
    \label{tab:cross_scene_transfer}
    \setlength{\tabcolsep}{3.0pt}
    \setlength{\aboverulesep}{0.6pt}
    \setlength{\belowrulesep}{0.6pt}
    \resizebox{\linewidth}{!}{%
    \begin{tabular}{lccccc} 
        \toprule
         Target Scene &  IoU (\%) & Ret. (\%) & Prec. (\%) & Rec. (\%) & F1 (\%) \\
        \midrule
        \texttt{plot\_462}  & 43.2 & 94.5 & 58.2 & 62.8 & 60.4 \\
        \texttt{plot\_463}  & 30.5 & 94.3 & 39.7 & 56.9 & 46.7 \\
        \texttt{plot\_464}  & 56.4 & 98.5 & 70.4 & 73.9 & 72.1 \\
        \texttt{plot\_465}  & 39.6 & 84.7 & 55.3 & 58.1 & 56.7 \\
        \texttt{plot\_466}  & 52.4 & 100.7 & 62.8 & 76.0 & 68.7 \\
        \texttt{plot\_467}  & 51.6 & 92.2 & 64.4 & 72.3 & 68.1 \\
        \midrule
        \textbf{Mean}       & \textbf{45.6} & \textbf{94.3} & \textbf{58.4} & \textbf{66.7} & \textbf{62.1} \\
        \bottomrule
    \end{tabular}%
    }
  \end{minipage}
  \hfill
  \begin{minipage}[t]{0.48\textwidth}
    \centering
    \caption{Cross-dataset 1-shot transfer evaluation from the 3DCotton to Wheat3DGS
    datasets. The ResNet50 encoder is trained on 3DCotton (\texttt{plant\_1}) and
    evaluated on unseen Wheat3DGS target plots. Retention (Ret.)
    represents the percentage of intra-scene 1-shot IoU preserved.}
    \label{tab:cross_dataset_transfer}
    \setlength{\tabcolsep}{3.0pt}
    \setlength{\aboverulesep}{0.6pt}
    \setlength{\belowrulesep}{0.6pt}
    \resizebox{\linewidth}{!}{%
    \begin{tabular}{lccccc} 
      \toprule
      Target Scene &  IoU (\%) & Ret. (\%) & Prec. (\%) & Rec. (\%) & F1 (\%) \\
      \midrule
      \texttt{plot\_461}  & 32.1 & 95.3 & 44.4 & 53.6 & 48.6 \\
      \texttt{plot\_462}  & 41.6 & 90.8 & 52.8 & 66.2 & 58.7 \\
      \texttt{plot\_463}  & 31.1 & 96.2 & 37.1 & 65.7 & 47.5 \\
      \texttt{plot\_464}  & 53.2 & 92.8 & 62.8 & 77.5 & 69.4 \\
      \texttt{plot\_465}  & 37.5 & 80.2 & 50.6 & 59.1 & 54.5 \\
      \texttt{plot\_466}  & 47.7 & 91.7 & 54.9 & 78.4 & 64.6 \\
      \texttt{plot\_467}  & 47.2 & 84.3 & 57.1 & 73.1 & 64.1 \\
      \midrule
      \textbf{Mean}       & \textbf{41.5} & \textbf{89.7} & \textbf{51.4} & \textbf{67.6} & \textbf{58.2} \\
      \bottomrule
    \end{tabular}%
    }
  \end{minipage}
\end{table}

The representations learned by DiFF can be directly applied to downstream tasks
on unseen scenes by utilizing the image encoder. To evaluate the transferability
of the image encoder trained via DiFF, we conducted a cross-scene transfer
experiment on the Wheat3DGS dataset. Specifically, we trained DiFF exclusively
on a single scene, \texttt{plot\_461}, and the resulting encoder was evaluated
on six unseen target plots under the 1-shot 2D setting by probing the projection
head. As shown in Table~\ref{tab:cross_scene_transfer}, the representations
learned via DiFF demonstrate strong cross-scene generalization. Across all six
unseen target plots, the encoder achieves an average IoU of 45.6\%, retaining
94.3\% of the performance attained by intra-scene models. Furthermore, the model
maintains strong discriminative precision (58.4\%) and recall (66.7\%), yielding
an overall mean F1 score of 62.1\%. 

To further evaluate the generalization of the learned encoder representations,
we performed a cross-dataset transfer experiment. Specifically, we trained DiFF
on a single scene from 3DCotton and evaluated the multi-view segmentation
performance on all Wheat3DGS plots using the 1-shot 2D setting. As shown in
Table~\ref{tab:cross_dataset_transfer}, the representations learned by the
encoder are robust, enabling accurate segmentation performance in new
environments. Across all plots, the encoder retains 89.7\% of the IoU attained
by intra-scene models, demonstrating strong transferability to new datasets.

\subsection{Multi-View Feature Consistency}
\label{sec:multi-view_feature_consistency}

\begin{figure}
\centering
\input{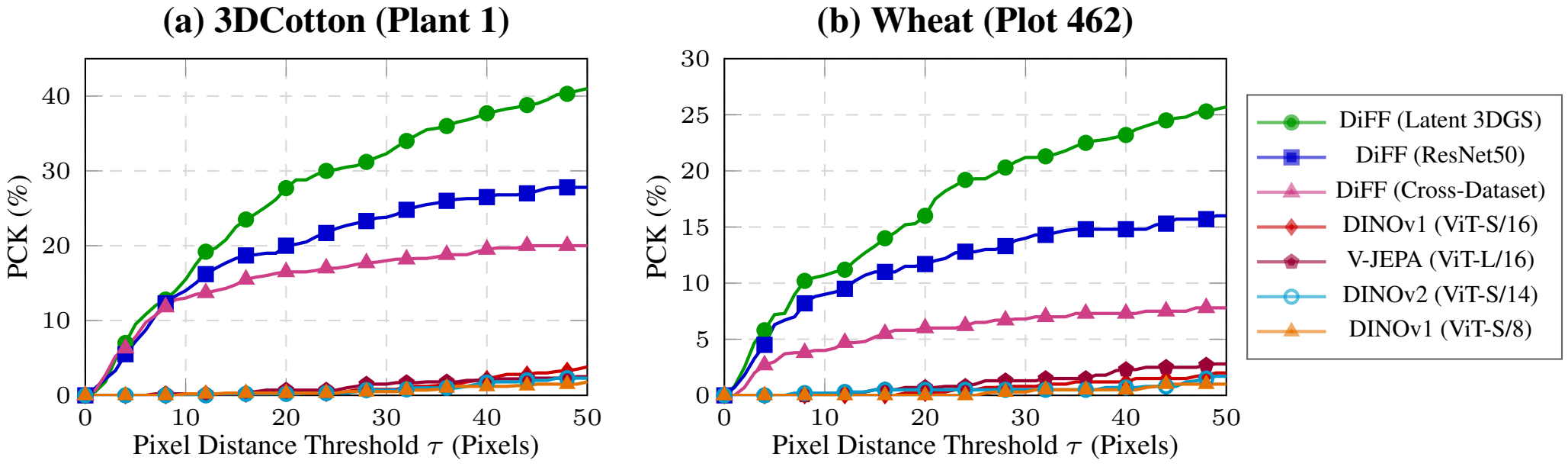}
\caption{Multi-view cycle consistency percentage of correct keypoints (PCK)
curves across (a) 3DCotton dataset (\texttt{plant\_1}) and (b) Wheat3DGS dataset
(\texttt{plot\_462}) comparing DiFF against self-supervised 2D and video
baselines (DINOv1, DINOv2, and V-JEPA). DiFF significantly reduces spatial cycle
drift across diverse scenes, achieving up to 41.0\% and 25.7\% PCK (and 20.0\%
and 7.8\% under cross-dataset transfer) at $\tau=50$\,px on the 3DCotton and
Wheat3DGS datasets, respectively, compared to self-supervised learning baselines
(PCK $\le 3.8\%$ and $\le 2.8\%$).}
\label{fig:cycle_consistency_pck}
\end{figure}

To directly evaluate whether structural 3D distillation improves multi-view
representation consistency, we measured cycle consistency keypoint drift across
novel viewpoints on the 3DCotton and Wheat3DGS benchmarks. Specifically, given a
query pixel in a source view, we establish nearest-neighbor feature
correspondences across intermediate frames and compute the Euclidean pixel drift
upon returning to the original view. Figure~\ref{fig:cycle_consistency_pck}
plots the percentage of correct keypoints (PCK) as a function of the pixel
distance error threshold $\tau \in [0, 50]$ pixels.

\begin{figure*}[t]
\centering
\begin{tikzpicture}[
    image node/.style={inner sep=0pt, outer sep=0pt, draw=black!20, line width=0.3pt},
    header node/.style={font=\small\bfseries, align=center, inner sep=2pt, anchor=south},
    row label/.style={font=\small\bfseries, align=center, rotate=90, anchor=center}
]

\def\colw{0.185\textwidth}
\def\colsep{0.006\textwidth}
\def\rowsep{1.2mm}

\node[header node] (h1) at (0.5*\colw, 0.1cm) {Input};
\node[header node] (h2) at (\colw + \colsep + 0.5*\colw, 0.1cm) {GT};
\node[header node] (h3) at (2*\colw + 2*\colsep + 0.5*\colw, 0.1cm) {0-Shot (3D)};
\node[header node] (h4) at (3*\colw + 3*\colsep + 0.5*\colw, 0.1cm) {1-Shot (2D)};
\node[header node] (h5) at (4*\colw + 4*\colsep + 0.5*\colw, 0.1cm) {1-Shot (3D)};

\node[image node, anchor=north] (r1c1) at (0.5*\colw, 0) {\includegraphics[width=\colw]{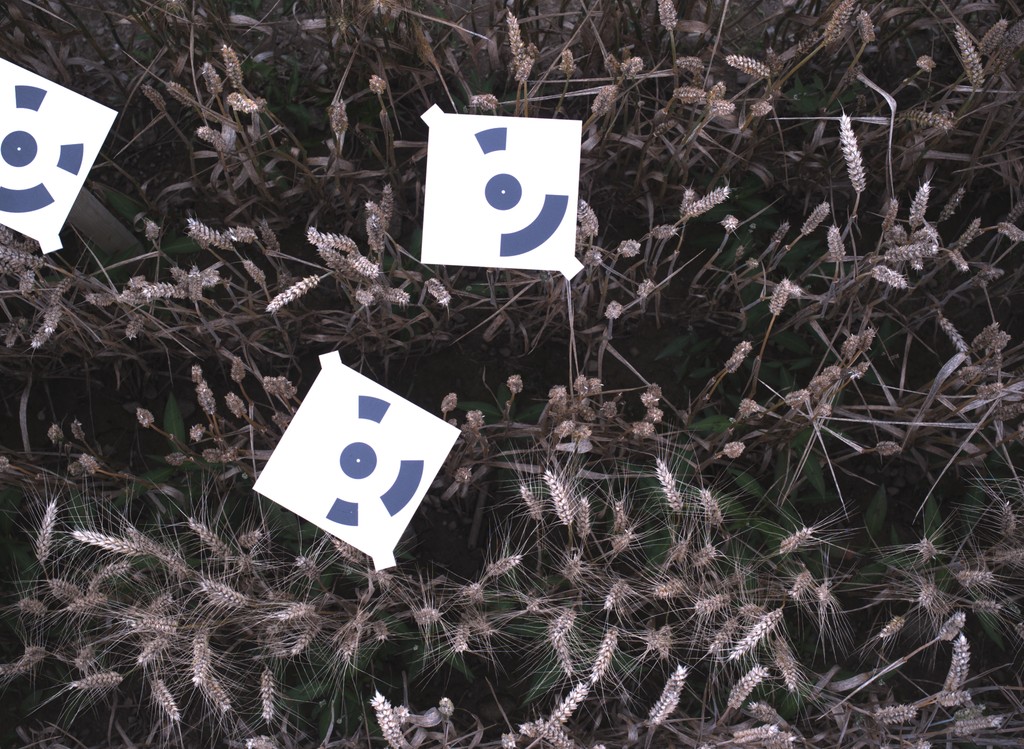}};
\node[image node, anchor=north] (r1c2) at (\colw + \colsep + 0.5*\colw, 0) {\includegraphics[width=\colw]{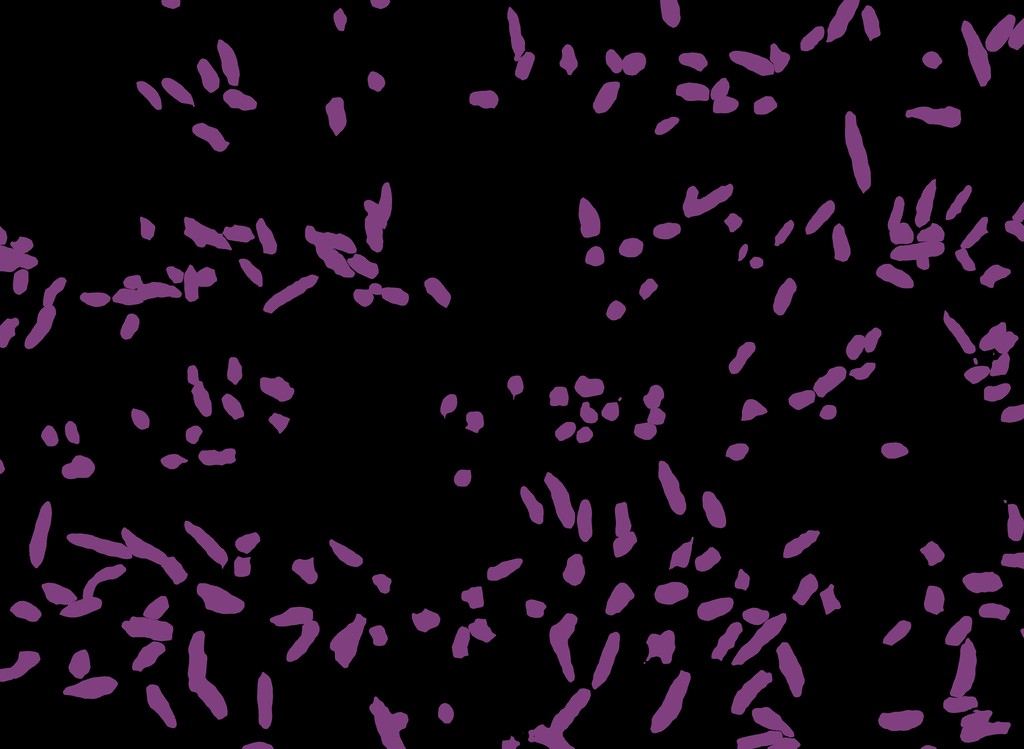}};
\node[image node, anchor=north] (r1c3) at (2*\colw + 2*\colsep + 0.5*\colw, 0) {\includegraphics[width=\colw]{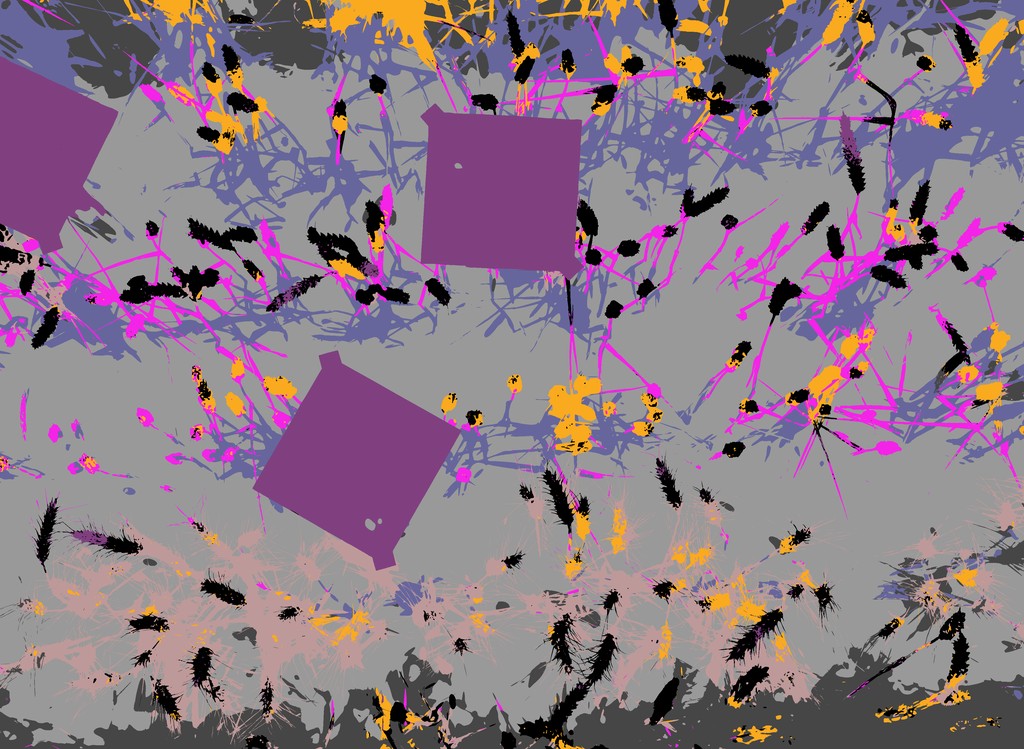}};
\node[image node, anchor=north] (r1c4) at (3*\colw + 3*\colsep + 0.5*\colw, 0) {\includegraphics[width=\colw]{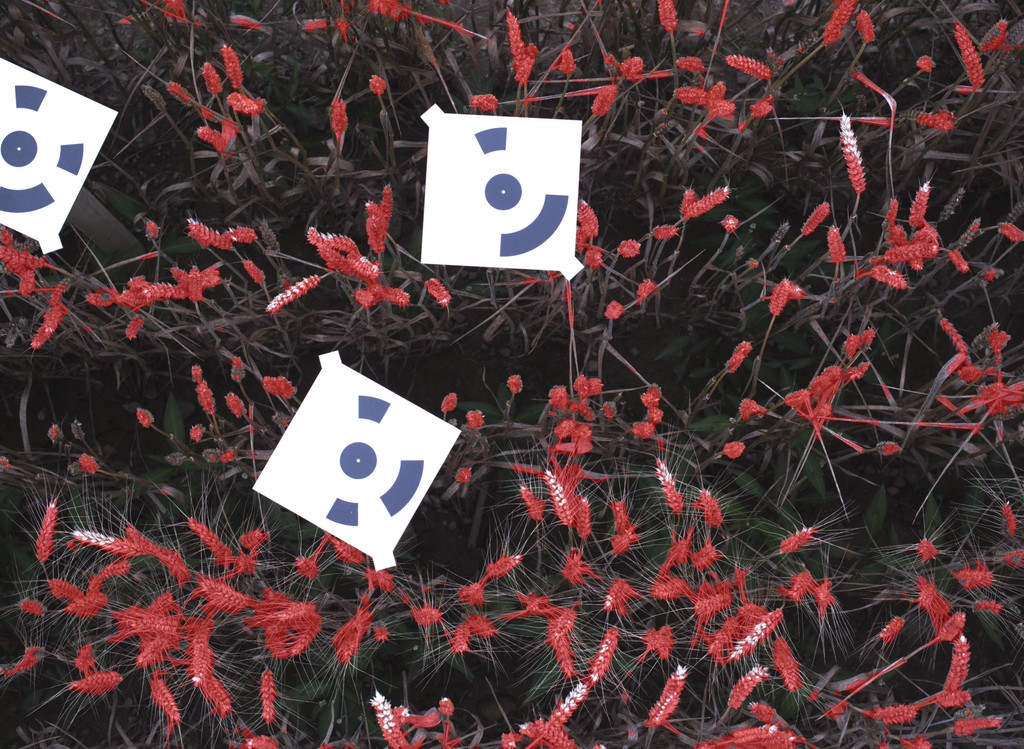}};
\node[image node, anchor=north] (r1c5) at (4*\colw + 4*\colsep + 0.5*\colw, 0) {\includegraphics[width=\colw]{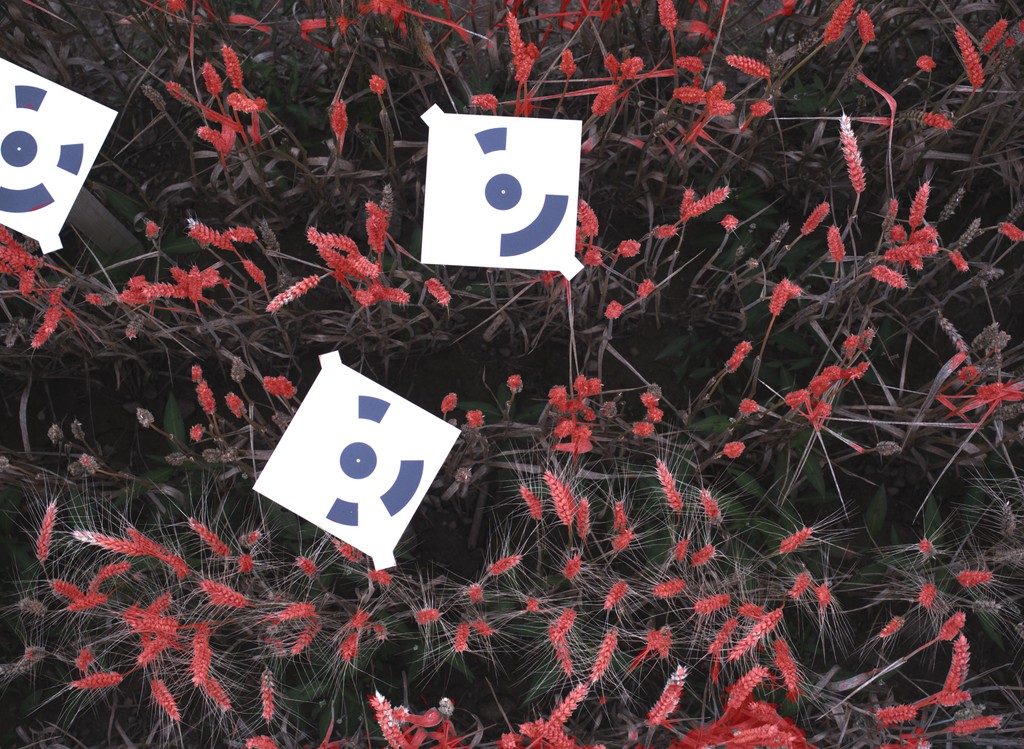}};

\node[image node, anchor=north] (r2c1) at ($(r1c1.south) + (0, -\rowsep)$) {\includegraphics[width=\colw]{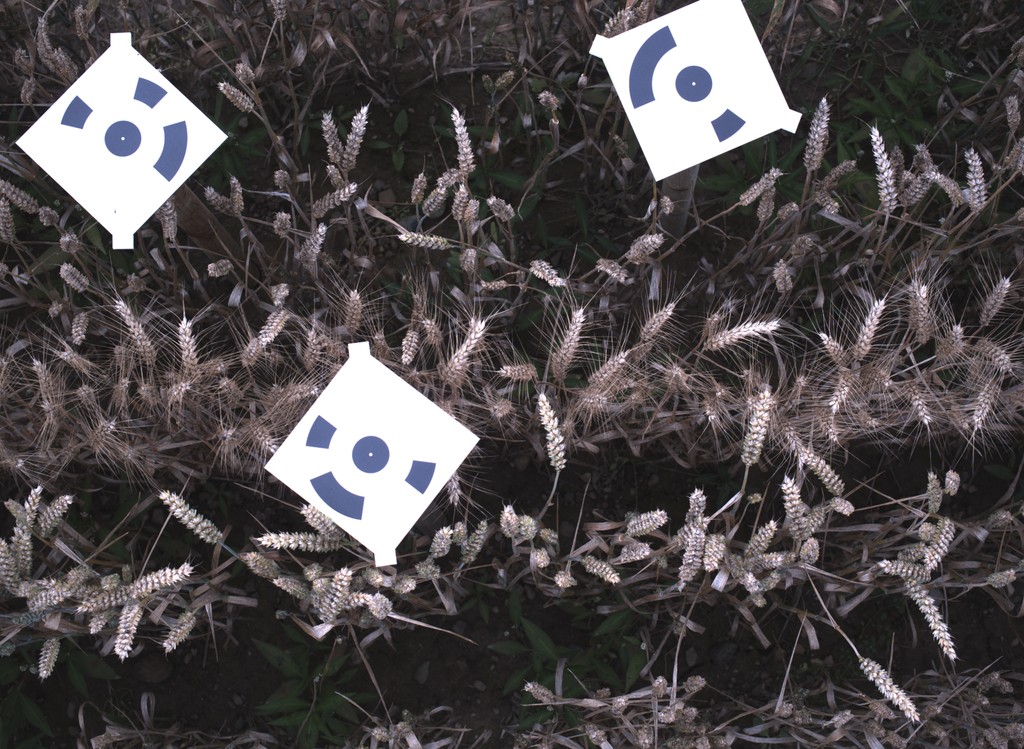}};
\node[image node, anchor=north] (r2c2) at ($(r1c2.south) + (0, -\rowsep)$) {\includegraphics[width=\colw]{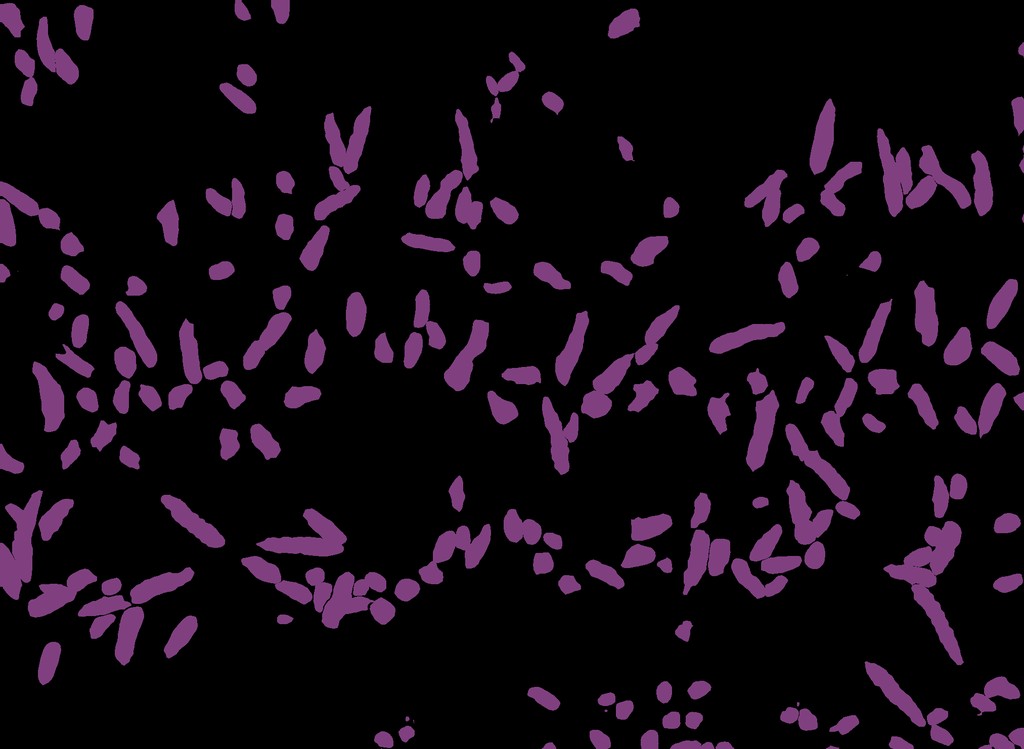}};
\node[image node, anchor=north] (r2c3) at ($(r1c3.south) + (0, -\rowsep)$) {\includegraphics[width=\colw]{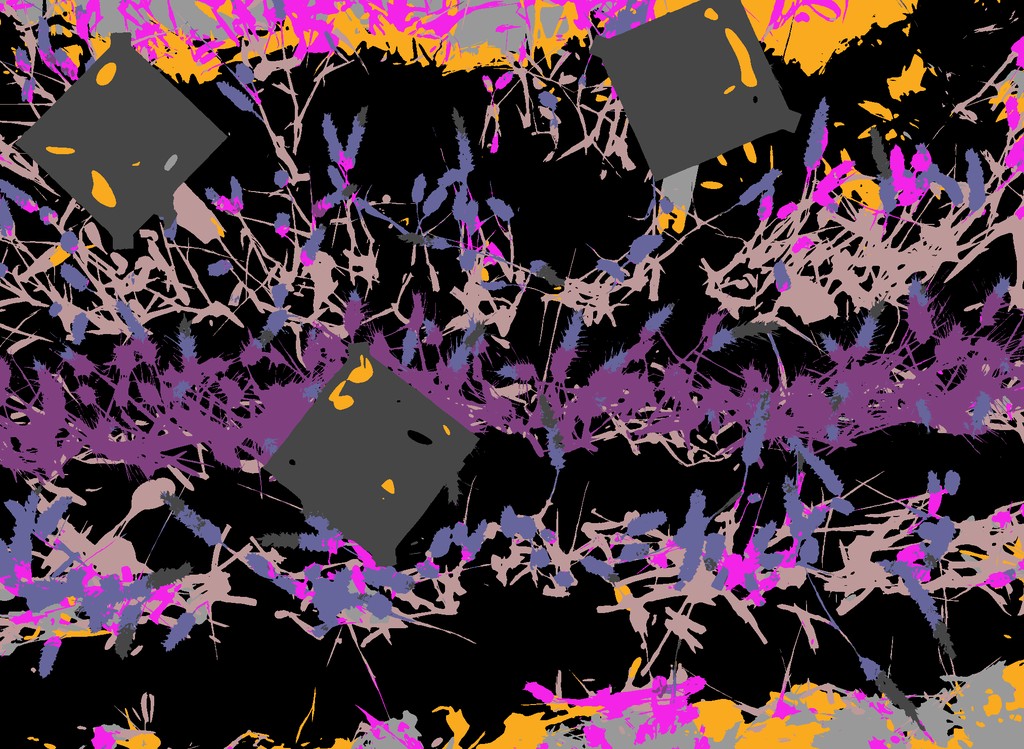}};
\node[image node, anchor=north] (r2c4) at ($(r1c4.south) + (0, -\rowsep)$) {\includegraphics[width=\colw]{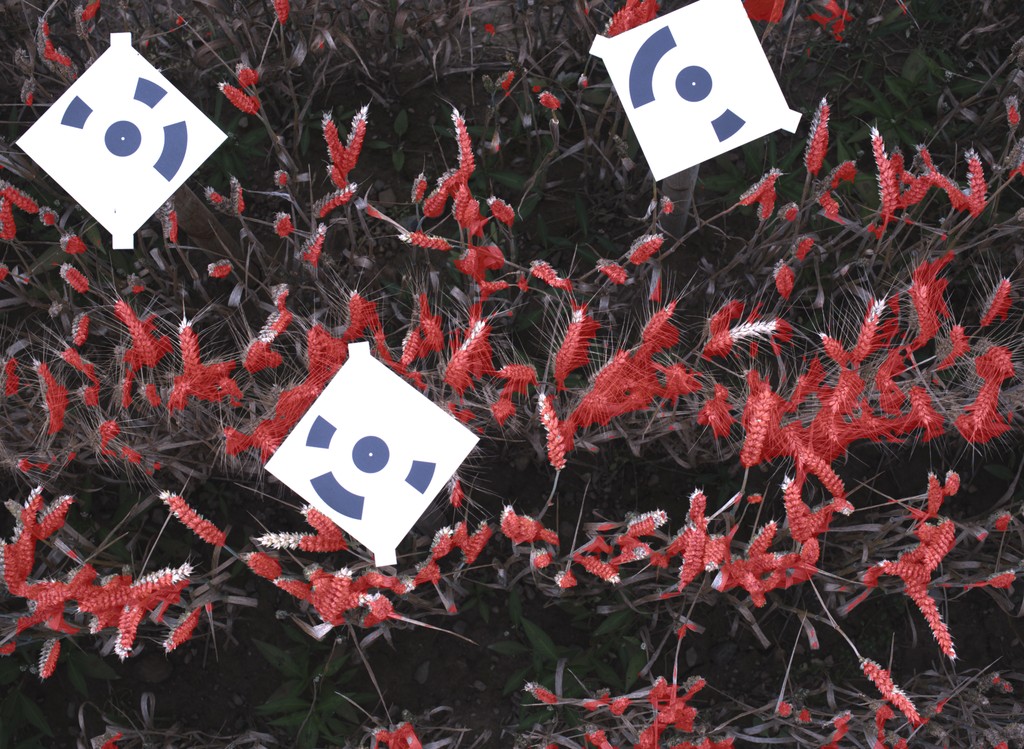}};
\node[image node, anchor=north] (r2c5) at ($(r1c5.south) + (0, -\rowsep)$) {\includegraphics[width=\colw]{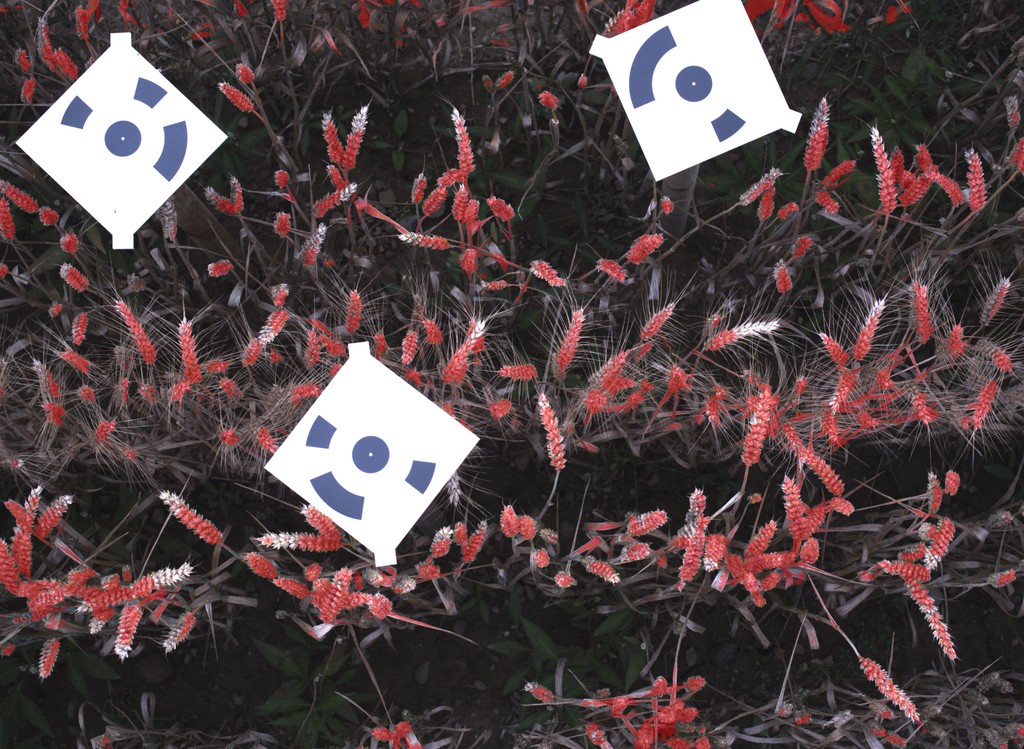}};

\node[image node, anchor=north] (r3c1) at ($(r2c1.south) + (0, -\rowsep)$) {\includegraphics[width=\colw]{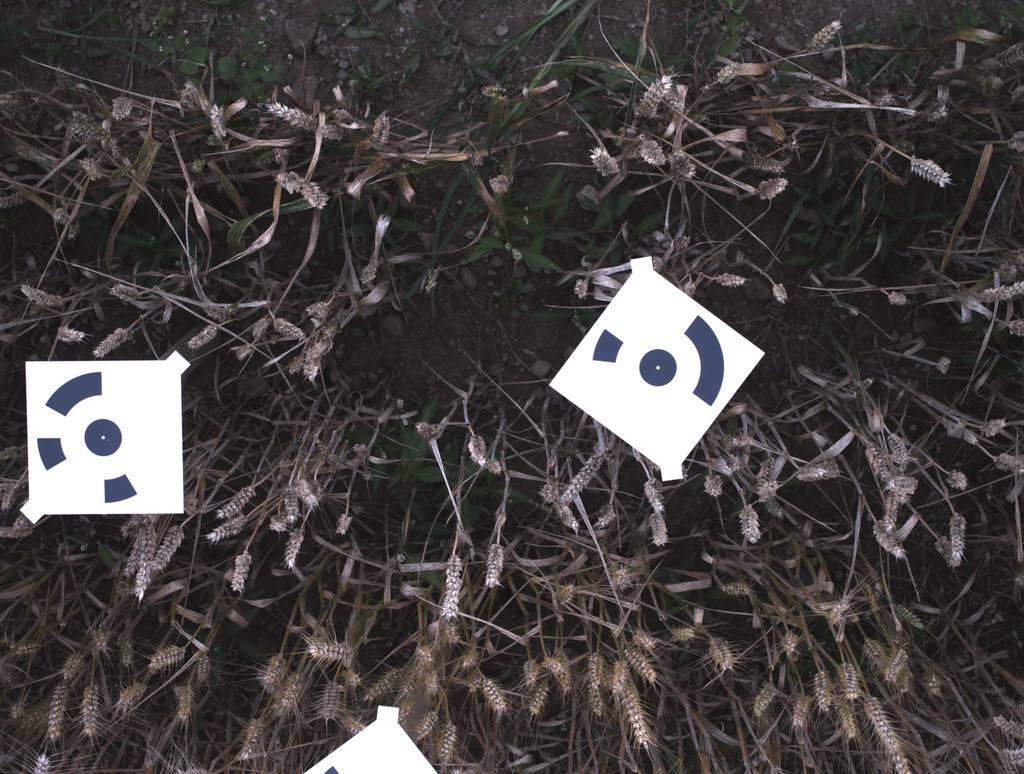}};
\node[image node, anchor=north] (r3c2) at ($(r2c2.south) + (0, -\rowsep)$) {\includegraphics[width=\colw]{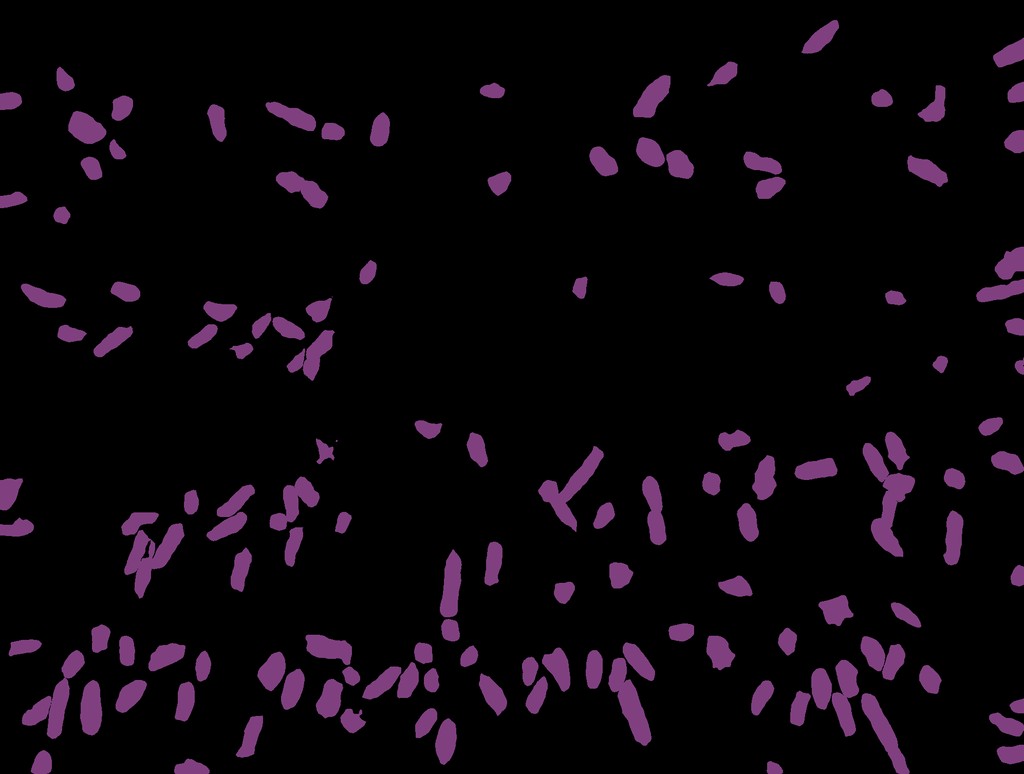}};
\node[image node, anchor=north] (r3c3) at ($(r2c3.south) + (0, -\rowsep)$) {\includegraphics[width=\colw]{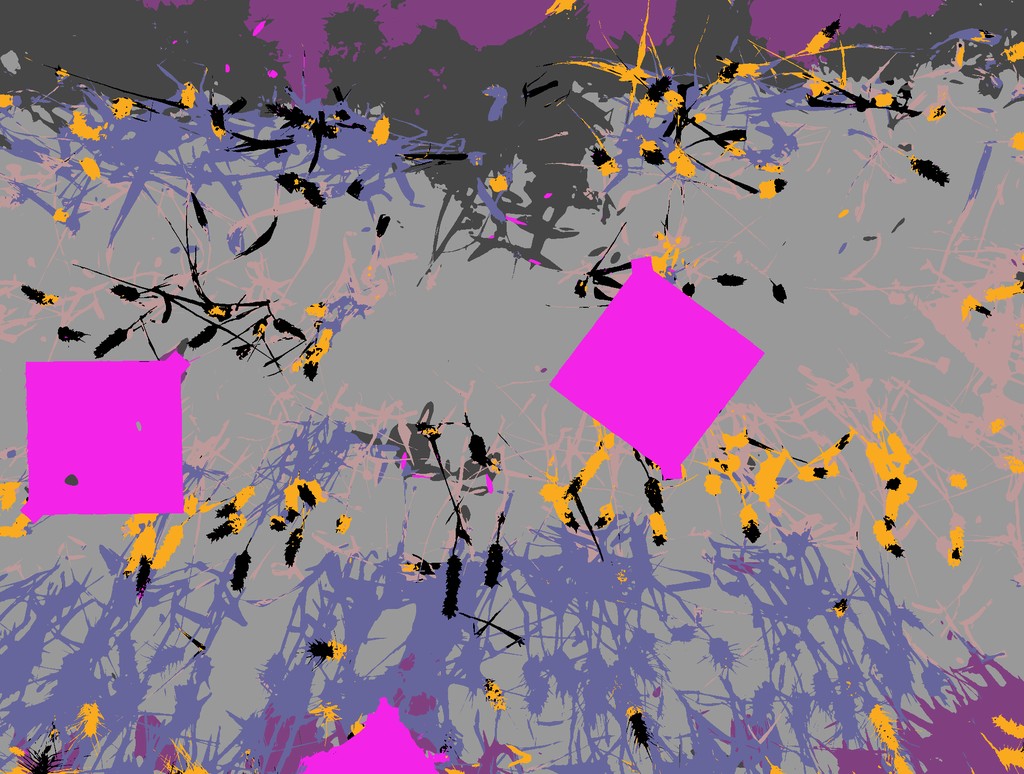}};
\node[image node, anchor=north] (r3c4) at ($(r2c4.south) + (0, -\rowsep)$) {\includegraphics[width=\colw]{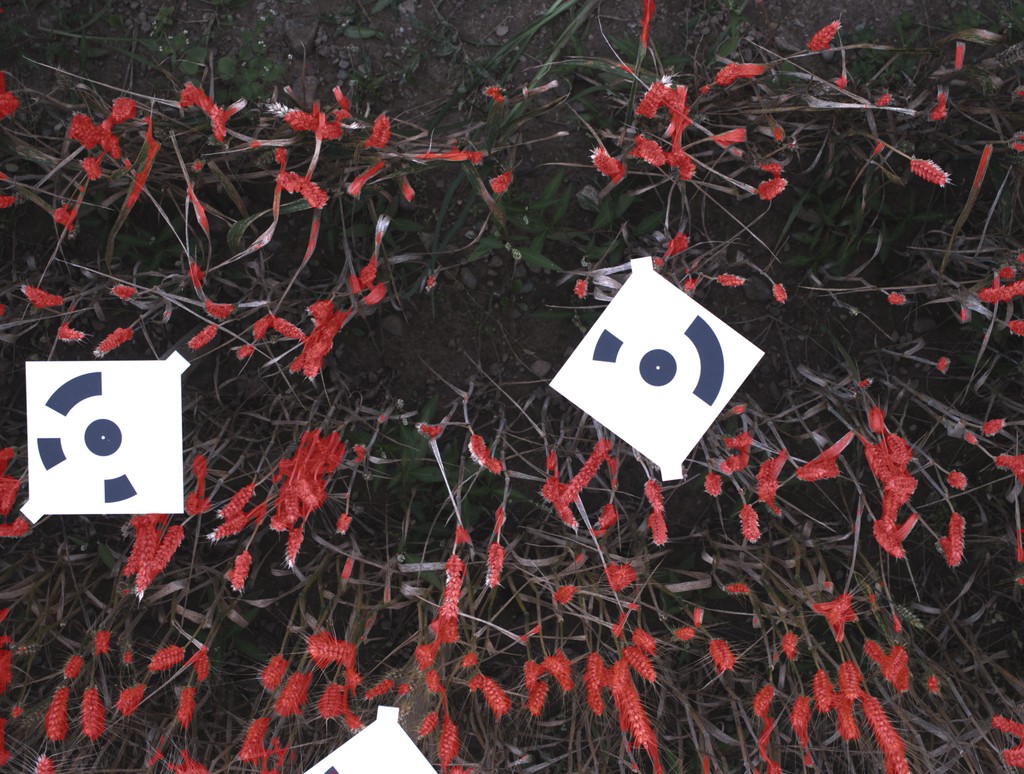}};
\node[image node, anchor=north] (r3c5) at ($(r2c5.south) + (0, -\rowsep)$) {\includegraphics[width=\colw]{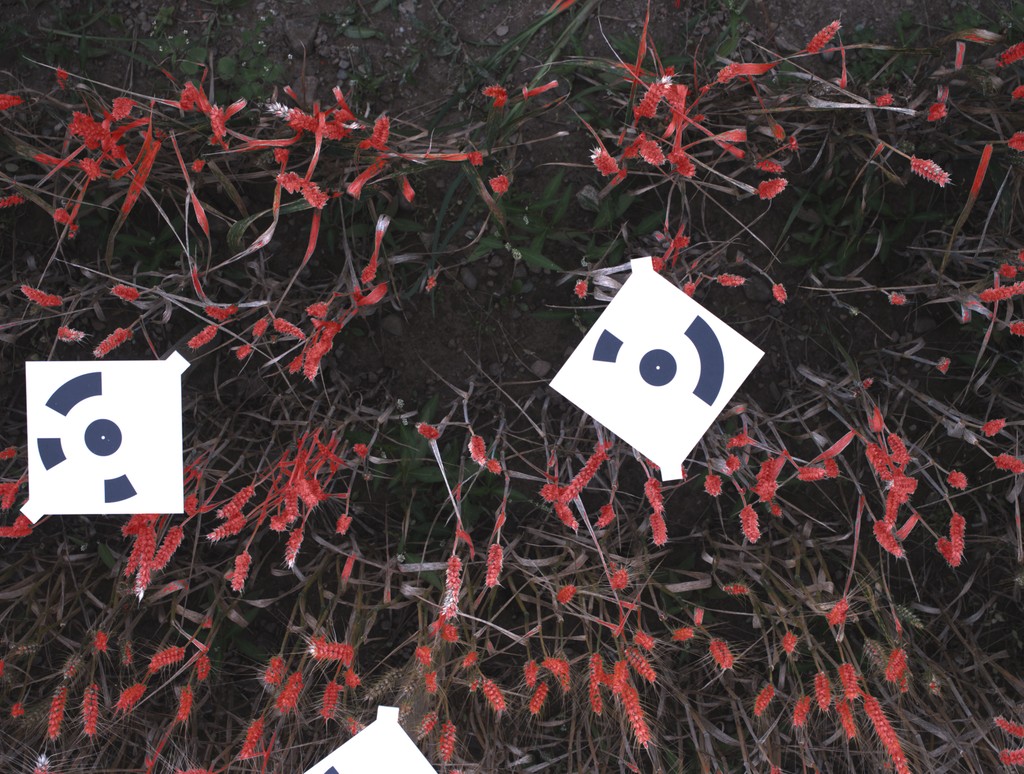}};

\node[row label] at ($(r1c1.north west)!0.5!(r1c1.south west) - (3mm, 0)$) {Plot 462};
\node[row label] at ($(r2c1.north west)!0.5!(r2c1.south west) - (3mm, 0)$) {Plot 465};
\node[row label] at ($(r3c1.north west)!0.5!(r3c1.south west) - (3mm, 0)$) {Plot 466};

\end{tikzpicture}
\caption{Qualitative semantic segmentation results on the Wheat3DGS dataset
across 0-shot, 1-shot (2D), and 1-shot (3D) evaluation protocols. DiFF
accurately delineates wheat heads from the background soil under
varying view angles without requiring manual annotations or pretrained
foundation models.}
\label{fig:qualitative_results}
\end{figure*}
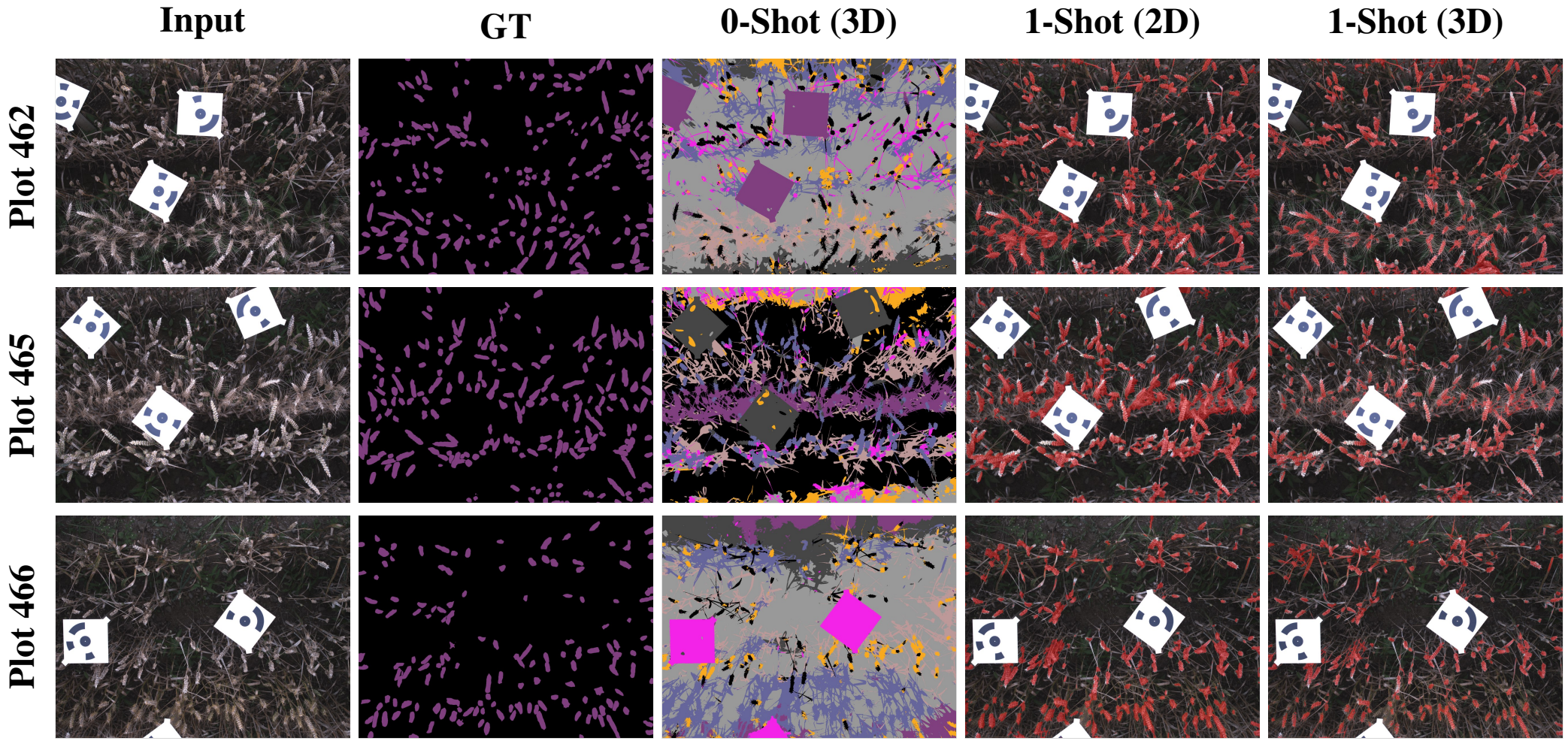

Standard 2D and video self-supervised models such as DINOv1, DINOv2, and V-JEPA
suffer severe keypoint drift across camera poses (PCK $\le 3.8\%$ on 3DCotton,
$\le 2.8\%$ on Wheat3DGS at $\tau=50$\,px). Notably, even though V-JEPA is
trained on large-scale video data, its predictive objective in 2D embedding
space fails to maintain spatial correspondences under camera motion and
perspective shifts. On the other hand, representations distilled via DiFF
achieve substantially higher correspondence accuracy, reaching a PCK of $41.0\%$
on 3DCotton and $25.7\%$ on Wheat3DGS for the 3D field ($27.8\%$ and $16.0\%$
for the in-scene 2D encoder) at $\tau=50$\,px. In particular, when transferred
across datasets without retraining, DiFF's encoder retains strong consistency
($20.0\%$ on 3DCotton, $7.8\%$ on Wheat3DGS), outperforming all foundation
baselines. This confirms that explicitly binding 2D features to an underlying 3D
geometric field imparts strong multi-view consistency constraints that
generalize across domains without artificial data augmentations.

\subsection{Qualitative Results}
\label{sec:qualitative_results}

Figure~\ref{fig:qualitative_results} presents qualitative segmentation results
on representative scenes from the Wheat3DGS dataset across 0-shot 3D, 1-shot 2D,
and 1-shot 3D evaluation settings. As shown, DiFF successfully produces
fine-grained, view-consistent semantic segmentation masks that clearly isolate
plant structures from background soil and clutter, even in the fully
unsupervised 0-shot setting. Furthermore, the 0-shot visualizations show clear
semantic understanding, as opposed to low-level appearance features, delineating
wheat heads from visually similar stems.

\begin{figure}
\centering
\begin{minipage}[b]{0.56\textwidth}
  \centering
  \begin{tikzpicture}
\begin{axis}[
    title={},
    xlabel={$k$},
    ylabel={IoU (\%)},
    xmin=-0.4, xmax=3.4,
    ymin=45, ymax=75,
    xtick={0, 1, 2, 3},
    xticklabels={0, 2, 4, 8},
    ytick={50, 55, 60, 65, 70},
    legend style={
        at={(1.03, 0.5)},
        anchor=west,
        legend columns=1,
        font=\footnotesize,
        fill=white,
        fill opacity=0.85,
        draw opacity=0.5,
        text opacity=1
    },
    ymajorgrids=true,
    grid style=dashed,
    width=0.62\linewidth,
    height=3.35cm
]

\addplot[
    color=blue,
    mark=square,
    thick
]
coordinates {
    (0, 57.77)
    (1, 59.45)
    (2, 59.34)
    (3, 58.09)
};

\addplot[
    color=green!70!black,
    mark=triangle,
    thick
]
coordinates {
    (0, 52.25)
    (1, 52.98)
    (2, 58.36)
    (3, 53.44)
};

\addplot[
    color=red,
    mark=*,
    thick
]
coordinates {
    (0, 65.87)
    (1, 67.55)
    (2, 68.60)
    (3, 67.21)
};

\legend{0-Shot 3D, 1-Shot 2D, 1-Shot 3D} 

\end{axis}
\end{tikzpicture}
  \caption{An ablation on $k$-nearest neighbors in $\mathcal{L}_{\text{KNN}}$ on
  the 3DCotton dataset. Enforcing spatial smoothness provides substantial
  improvements over unregularized baselines.}
  \label{fig:k_ablation}
\end{minipage}%
\hfill
\begin{minipage}[b]{0.38\textwidth}
  \centering
  \captionof{table}{Best segmentation accuracy and corresponding $k$ value for
  each method on the 3DCotton dataset.}
  \label{tab:best_segmentation_3dcotton}
  \vspace{6pt}
  \small
  \setlength{\tabcolsep}{4pt}
  \begin{tabular}{lcc}
  \toprule
  Method & $k$ & IoU (\%) \\
  \midrule
  0-Shot 3D       & 2                    & 59.5                   \\
  1-Shot 2D       & 4                    & 58.4                   \\
  1-Shot 3D       & 4                    & \cellcolor{red!15}\textbf{68.6}                  \\
  \bottomrule
  \end{tabular}
  \vspace{12pt}
\end{minipage}
\end{figure}

\subsection{Ablation Studies on 3DCotton}
\label{sec:ablations}

We performed extensive ablation experiments on the 3DCotton dataset to isolate
the impact of our proposed core components, specifically evaluating 3D spatial
smoothness regularization ($\mathcal{L}_{\text{KNN}}$), latent optimization step
progression, and 2D image encoder backbones.

\subsubsection{Effect of 3D $k$-Nearest-Neighbor Smoothness}
\label{subsubsec:effect_of_3d_k-nearest_neighbors_smoothness}

To quantify the impact of spatial regularization on the 3D feature field, we
evaluated the segmentation accuracy (IoU) on 3DCotton across varying numbers of
3D nearest neighbors $k$ used in $\mathcal{L}_{\text{KNN}}$. The optimal
settings for $k$ and the corresponding segmentation performance of each method
are shown in Table~\ref{tab:best_segmentation_3dcotton}.
Figure~\ref{fig:k_ablation} depicts the ablation trajectories across the 0-shot
3D, 1-shot 2D, and 1-shot 3D protocols.

Without 3D spatial regularization ($k=0$), performance drops significantly
across all evaluation modes on 3DCotton. As shown in
Figure~\ref{fig:k_ablation}, setting $k=4$ nearest neighbors achieves optimal
performance across two of the three evaluation modes, yielding substantial
accuracy gains for 1-shot 2D and 1-shot 3D over unregularized baselines.
Enforcing local feature coherence among neighboring Gaussians in 3D coordinate
space prevents noisy, view-dependent feature inconsistencies. Nonetheless,
larger neighbor counts ($k=8$) cause mild feature over-smoothing across semantic
object boundaries.

\subsubsection{Training Dynamics and 2D Encoder Architectures}
\label{subsubsec:training_dynamics}

\begin{figure}
\centering
\begin{subfigure}[b]{0.32\textwidth}
    \centering
    \begin{tikzpicture}[scale=0.48]
    \begin{axis}[
        title={},
        xlabel={Steps},
        ylabel={IoU (\%)},
        xmin=0, xmax=1000,
        ymin=0, ymax=60,
        xtick={0, 200, 400, 600, 800, 1000},
        legend pos=south east,
        grid=both
    ]
    \addplot[color=green!70!black, mark=triangle, thick] coordinates {
        (0,0) (100,15.95) (200,30.92) (300,53.45) (400,56.56)
        (500,56.82) (600,57.94) (700,56.8) (800,55.64) (900,56.64) (1000,58.09)
    };
    \addplot[color=red, mark=*, thick] coordinates {
        (0,0) (100,11.24) (200,35) (300,40.66) (400,50.35)
        (500,53.57) (600,50.85) (700,55.1) (800,52.49) (900,54.13) (1000,54.6)
    };
    \addplot[color=blue, mark=square, thick] coordinates {
        (0,0) (100,9.48) (200,24.45) (300,53.24) (400,55.57)
        (500,51.7) (600,53.15) (700,53.9) (800,54.59) (900,54.68) (1000,54.89)
    };
    \legend{ResNet50, ResNet18, ViT-T/16}
    \end{axis}
    \end{tikzpicture}
    \caption{0-Shot 3D}
\end{subfigure}
\hfill
\begin{subfigure}[b]{0.32\textwidth}
    \centering
    \begin{tikzpicture}[scale=0.48]
    \begin{axis}[
        title={},
        xlabel={Steps},
        ylabel={IoU (\%)},
        xmin=0, xmax=1000,
        ymin=0, ymax=60, 
        xtick={0, 200, 400, 600, 800, 1000},
        legend pos=south east,
        grid=both
    ]
    \addplot[color=green!70!black, mark=triangle, thick] coordinates {
        (0,0) (100,24.1) (200,36.65) (300,44.08) (400,46.68)
        (500,48.96) (600,50.66) (700,52.5) (800,52.3) (900,52.96) (1000,53.44)
    };
    \addplot[color=red, mark=*, thick] coordinates {
        (0,0) (100,25.77) (200,38.51) (300,42.54) (400,44.9)
        (500,47.76) (600,49.03) (700,49.92) (800,50.15) (900,51.11) (1000,52.07)
    };
    \addplot[color=blue, mark=square, thick] coordinates {
        (0,0) (100,0.21) (200,0.42) (300,2.09) (400,3.2)
        (500,8.12) (600,13.24) (700,21.08) (800,24.77) (900,29.48) (1000,32.22)
    };
    \legend{ResNet50, ResNet18, ViT-T/16}
    \end{axis}
    \end{tikzpicture}
    \caption{1-Shot 2D}
\end{subfigure}
\hfill
\begin{subfigure}[b]{0.32\textwidth}
    \centering
    \begin{tikzpicture}[scale=0.48]
    \begin{axis}[
        title={},
        xlabel={Steps},
        ylabel={IoU (\%)},
        xmin=0, xmax=1000,
        ymin=0, ymax=80, 
        xtick={0, 200, 400, 600, 800, 1000},
        legend pos=south east,
        grid=both
    ]
    \addplot[color=green!70!black, mark=triangle, thick] coordinates {
        (0,0) (100,4.22) (200,34.32) (300,37.02) (400,56.62)
        (500,64.37) (600,67.16) (700,67.14) (800,67.07) (900,67.08) (1000,67.21)
    };
    \addplot[color=red, mark=*, thick] coordinates {
        (0,0) (100,2.28) (200,13.52) (300,28.88) (400,48.12)
        (500,53.89) (600,64.09) (700,65.42) (800,66.52) (900,66.1) (1000,63.9)
    };
    \addplot[color=blue, mark=square, thick] coordinates {
        (0,0) (100,13.15) (200,20.7) (300,14.14) (400,27.53)
        (500,33.22) (600,41.13) (700,49.06) (800,55.15) (900,62.57) (1000,62.17)
    };
    \legend{ResNet50, ResNet18, ViT-T/16}
    \end{axis}
    \end{tikzpicture}
    \caption{1-Shot 3D}
\end{subfigure} \caption{Segmentation accuracy (IoU vs.
latent distillation steps) across 2D image encoder architectures (ResNet50,
ResNet18, ViT-T/16) on the 3DCotton dataset.}
\label{fig:steps_ablation}
\end{figure}
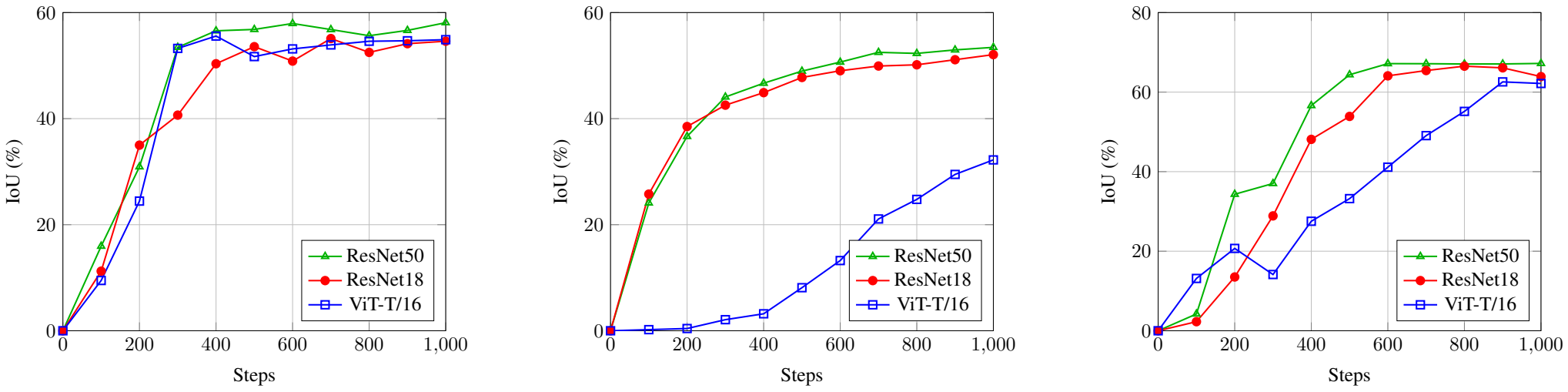

We analyzed the training dynamics of the latent distillation over optimization
steps on 3DCotton for three 2D image encoder backbones:
ResNet18~\citep{he2016deep}, ResNet50, and
ViT-T/16~\citep{dosovitskiy2020image,touvron2021training}.
Figure~\ref{fig:steps_ablation} compares the performance trajectories of each
encoder for the 0-shot 3D, 1-shot 2D, and 1-shot 3D evaluation modes. All
backbones demonstrate rapid learning during initial distillation, with ResNet50
stabilizing smoothly as optimization progresses. Convolutional backbones achieve
higher final performance and faster convergence than ViT-T/16. In 1-shot 2D,
ViT-T/16 requires more optimization steps to learn spatial correspondences
without pretraining or spatial inductive biases, whereas ResNet50 achieves
superior performance due to its inherent translation equivariance and
hierarchical spatial downsampling.

\section{Conclusion}
\label{conclusion}

We introduced SfS via DiFF, a new paradigm for unsupervised representation
learning from multi-view images that leverages 3D multi-view geometry as a
natural constraint. By performing bidirectional distillation between 3D Gaussian
feature fields and 2D image encoders, DiFF successfully learns view-consistent
semantic descriptors from scratch without relying on pretrained foundation
models, heavy 2D data augmentations, or momentum encoders. Our loss formulation
combines latent MSE, SIGReg regularization, and 3D spatio-semantic KNN
smoothness, ensuring semantically rich 2D and 3D feature representations.
Downstream evaluations on 0-shot 3D unsupervised clustering and 1-shot
novel-view segmentation on the Wheat3DGS and 3DCotton datasets confirm that
structural multi-view constraints are highly effective for learning meaningful
semantic visual representations. Future work includes expanding DiFF to
multi-scene generalizable representations, incorporating temporal dynamic
modeling for non-rigid video scenes, and applying it to multiple imaging
modalities.

\subsection*{AI use statement}

In this work, generative AI tools were used to assist with source code
development, generating TikZ code for figures, plots, and tables, and performing
grammar, style, and technical manuscript editing. Generative AI was not used for
narrative drafting, hypothesis generation, or scientific analysis. We have
reviewed all AI-assisted work and take full responsibility for this work,
including its claims and code artifacts.

\subsection*{Ethics statement}

This work focuses on unsupervised representation learning from public multi-view
image datasets. It does not involve human subjects, sensitive personal data, or
harmful application domains.

\subsection*{Reproducibility statement}

To ensure complete reproducibility, all major hyperparameter settings,
mathematical formulations, network architecture choices, and loss definitions
are detailed in Section~\ref{sec:methodology} and
Section~\ref{subsec:implementation_details}. 


\subsubsection*{Acknowledgments}
\label{subsubsec:acknowledgements}

This material is based upon work supported by the United States Department of
Agriculture (USDA) under Agricultural Research Service CRIS Project
\#6066-21310-006-000-D and agreement \mbox{\#58-6066-3-050}. Jordan A.~James was
supported by a fellowship from the Hispanic Association of Colleges and
Universities (HACU).

\bibliography{semantics_from_structure_unsupervised_representation_learning_from_multi-view_images_via_distillation_with_feature_fields}
\bibliographystyle{iclr2027_conference}

\appendix

\section{Appendix}
\label{sec:appendix}

Additional architectural details, ablation studies, and qualitative segmentation
overlays are provided in the sections below.

\subsection{Implementation Details}
\label{subsec:implementation_details}

Our framework is implemented in PyTorch and utilizes the \texttt{gsplat} CUDA
library~\citep{ye2025gsplat} for tile-based rasterization. Training consists of
two sequential phases, detailed below.
\begin{itemize}
  \item \textbf{Stage 1: Geometry and Appearance Optimization.} We trained the
  3DGS for 30,000 steps using the Adam optimizer to establish scene geometry and
  appearance following the standard 3DGS training recipe~\citep{kerbl20233d}.
  \item \textbf{Stage 2: Latent Feature Distillation.} The geometric parameters
  ($\mu, \Sigma, \alpha$) and colors $c$ are frozen. We set the latent dimension
  $D=16$ and trained the latent features $f_i$ and 2D encoder weights $E_\theta$
  for 1,000 steps using the Adam optimizer with learning rates of $1.0 \times
  10^{-4}$ for the 3D latent features and $1.0 \times 10^{-3}$ for the encoder
  components. 
\end{itemize}
We set the tunable loss weights to $\lambda_{\text{SIGReg}} = 1.0 \times
10^{-3}$ and $\lambda_{\text{KNN}} = 1.0$. All experiments were conducted on a
single consumer-grade GPU using a ResNet50 encoder with $k=4$ nearest neighbors
for 3D regularization, unless otherwise stated. Additional experiment details and
parameters are provided in Table~\ref{tab:hyperparameters}.

\begin{table}
\centering
\small
\caption{Hyperparameter and architectural specifications for DiFF.}
\label{tab:hyperparameters}
\begin{tabular}{ll}
\toprule
\textbf{Hyperparameter / Setting} & \textbf{Value} \\
\midrule
\multicolumn{2}{l}{\textit{\textbf{Dataset and Views}}} \\
Training resolution & $2048 \times 1498$ (Wheat); $1920 \times 1440$ (Cotton) \\
Frames per scene (train) & 30 (Wheat); 191 (Cotton) \\
Views per step (batch size) & 1 \\
\midrule
\multicolumn{2}{l}{\textit{\textbf{Distillation (Stage 2)}}} \\
Latent feature dimension $D$ & 16 \\
2D backbone & ResNet50 \\
Optimizer and steps & Adam, 1,000 steps ($\text{lr}_{\text{3D}} = 10^{-4}$, $\text{lr}_{\text{2D}} = 10^{-3}$) \\
Rendering opacity threshold & $\alpha(p) \ge 0.1$ \\
KNN neighborhood & $k=4$, $|S| = 8{,}192$ points \\
KNN loss weight $\lambda_{\text{KNN}}$ & 1.0 \\
\midrule
\multicolumn{2}{l}{\textit{\textbf{SIGReg Regularizer}}} \\
1D random projections $P$ & 1,024 unit vectors on $\mathbb{S}^{D-1}$ \\
Quadrature grid & 17 knots on $[0, 3]$, $dt = 0.1875$ \\
Quadrature window & Damped Gaussian $w(t) = \exp(-t^2/2)$ \\
Subsampled active pixels $M$ & $M \le 1{,}024$ \\
SIGReg loss weight $\lambda_{\text{SIGReg}}$ & $1.0 \times 10^{-3}$ \\
\midrule
\multicolumn{2}{l}{\textit{\textbf{1-Shot Classifier}}} \\
Logistic regression & $L_2$ penalty ($C=1.0$), L-BFGS, max 200 iter \\
Class balancing & Balanced weights, negative samples $\le 2 \times N_{\text{pos}}$ \\
Decision thresholds $\tau$ & 0.73 (2D), 0.715 (3D) \\
\midrule
\multicolumn{2}{l}{\textit{\textbf{2D LeJEPA Baseline}}} \\
Training setup & 1,000 steps, batch size 4 \\
Backbone        & ResNet-50 \\
Multi-crop views $V$ & $V=4$ ($s \in [0.2, 1.0]$, jitter, blur, flip) \\
Projector & 2-layer MLP ($16 \to 256 \to 128$), AdamW ($\text{lr} \in [10^{-5}, 10^{-3}]$) \\
Auxiliary loss weight $\lambda$ & 0.05 (dual projector + spatial SIGReg) \\
\midrule
\multicolumn{2}{l}{\textit{\textbf{Cycle PCK Protocol}}} \\
Evaluation loop & 3-hop closed loop ($I_0 \to I_8 \to I_{16} \to I_0$) \\
Query keypoints $N$ & 600 points on foreground mask \\
Search strategy & Global exhaustive search across feature map \\
Feature strides & 1 (DiFF 3DGS), 8 (DiFF 2D), 8/14/16 (DINOv1/v2) \\
\bottomrule
\end{tabular}
\end{table}

\begin{table}
\centering
\caption{Multi-view semantic segmentation results on the 3D-OVS dataset (IoU
\%).}
\label{tab:3d_ovs_results}
\setlength{\tabcolsep}{3pt}
\begin{tabular}{l l c c c c c | c}
  \toprule
  Method & Setting & bed & bench & room & sofa & lawn & mean \\
  \midrule
  DiFF   & 1-shot 3D           & 61.3 & 64.8 & 53.5 & 63.1 & 58.7 & 60.3 \\
  \bottomrule
\end{tabular}%
\end{table}%

\subsection{Experiments on the 3D-OVS Dataset}
\label{subsec:experiments_on_the_3d-ovs_dataset}

We evaluated the 3D representations learned by DiFF on the
3D-OVS~\citep{liu2023weakly} dataset to validate the generalization ability of
our bidirectional distillation framework on multi-class scenes. 3D-OVS provides
five calibrated multi-view scenes of indoor and outdoor environments. Each scene
contains between 20 and 30 images with high-quality ground-truth semantic mask
annotations for multiple semantic classes for 5 selected frames. 

\begin{figure*}[t]
\centering
\begin{tikzpicture}[
    image node/.style={inner sep=0pt, outer sep=0pt, draw=black!25, line width=0.3pt},
    header node/.style={font=\small\bfseries, align=center, inner sep=2pt, anchor=south},
    super header/.style={font=\small\bfseries\color{blue!70!black}, align=center, inner sep=2pt, anchor=south},
    row label/.style={font=\small\bfseries, align=center, rotate=90, anchor=center}
]

\def\colw{0.155\textwidth}
\def\rowh{0.11625\textwidth}
\def\colstep{0.158\textwidth}
\def\viewgap{0.0025\textwidth}
\def\rowstep{0.120\textwidth}

\node[super header] at (1*\colstep + 0.5*\colw, 0.65cm) {View Angle 1};
\node[super header] at (3*\colstep + \viewgap + 1*\colstep + 0.5*\colw, 0.65cm) {View Angle 2};

\node[header node] at (0*\colstep + 0.5*\colw, 0.1cm) {Input};
\node[header node] at (1*\colstep + 0.5*\colw, 0.1cm) {GT};
\node[header node] at (2*\colstep + 0.5*\colw, 0.1cm) {1-Shot (3D)};

\node[header node] at (3*\colstep + \viewgap + 0*\colstep + 0.5*\colw, 0.1cm) {Input};
\node[header node] at (3*\colstep + \viewgap + 1*\colstep + 0.5*\colw, 0.1cm) {GT};
\node[header node] at (3*\colstep + \viewgap + 2*\colstep + 0.5*\colw, 0.1cm) {1-Shot (3D)};

\node[image node, anchor=north west] at (0*\colstep, 0) {\includegraphics[width=\colw, height=\rowh]{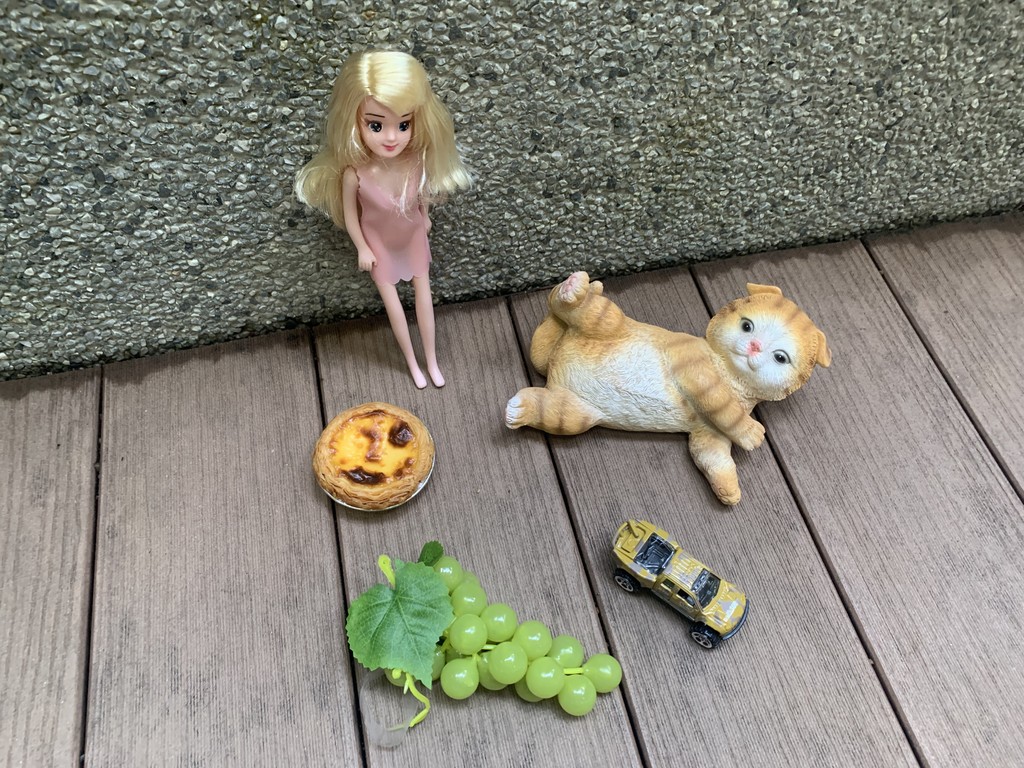}};
\node[image node, anchor=north west] at (1*\colstep, 0) {\includegraphics[width=\colw, height=\rowh]{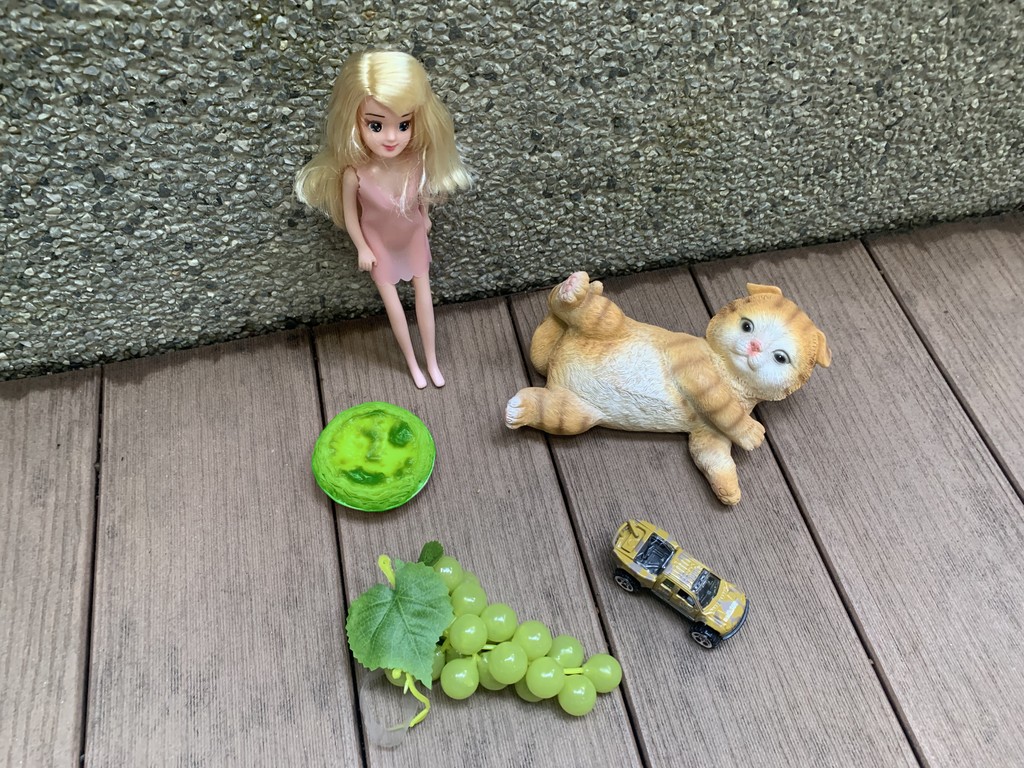}};
\node[image node, anchor=north west] at (2*\colstep, 0) {\includegraphics[width=\colw, height=\rowh]{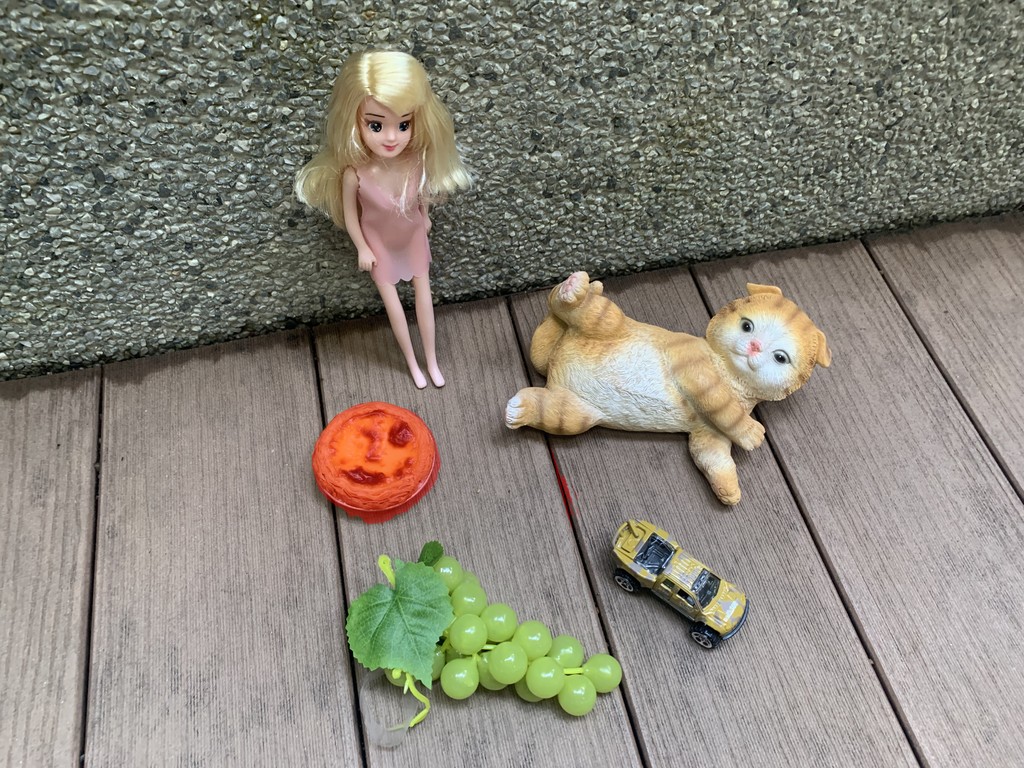}};

\node[image node, anchor=north west] at (3*\colstep + \viewgap, 0) {\includegraphics[width=\colw, height=\rowh]{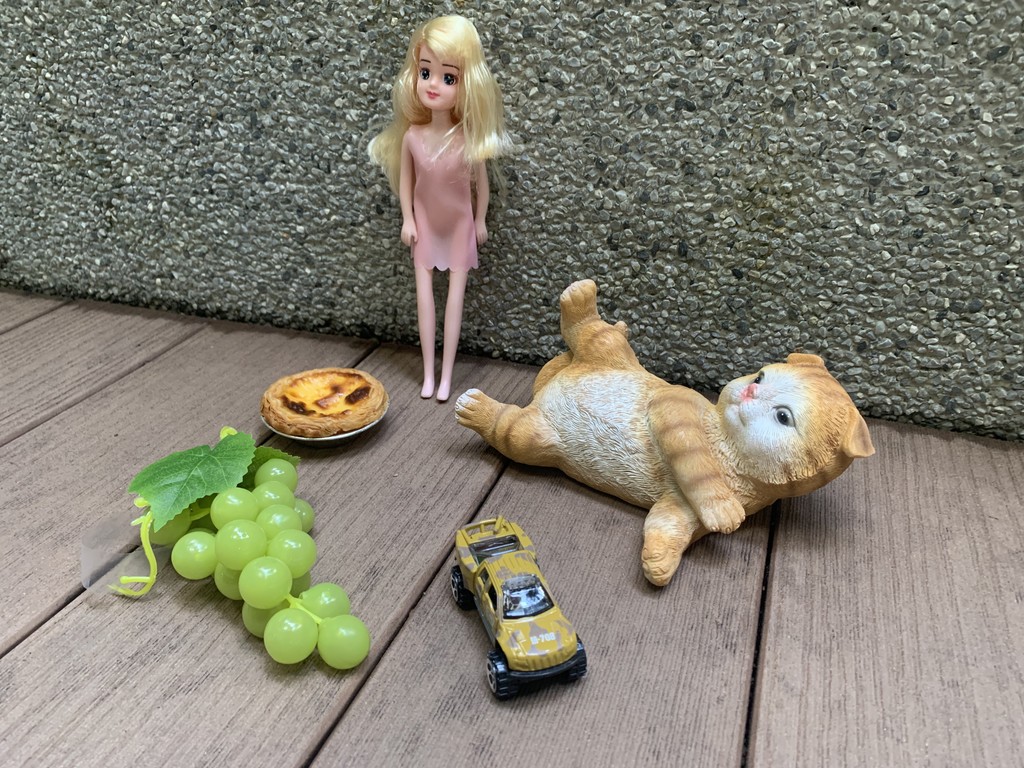}};
\node[image node, anchor=north west] at (4*\colstep + \viewgap, 0) {\includegraphics[width=\colw, height=\rowh]{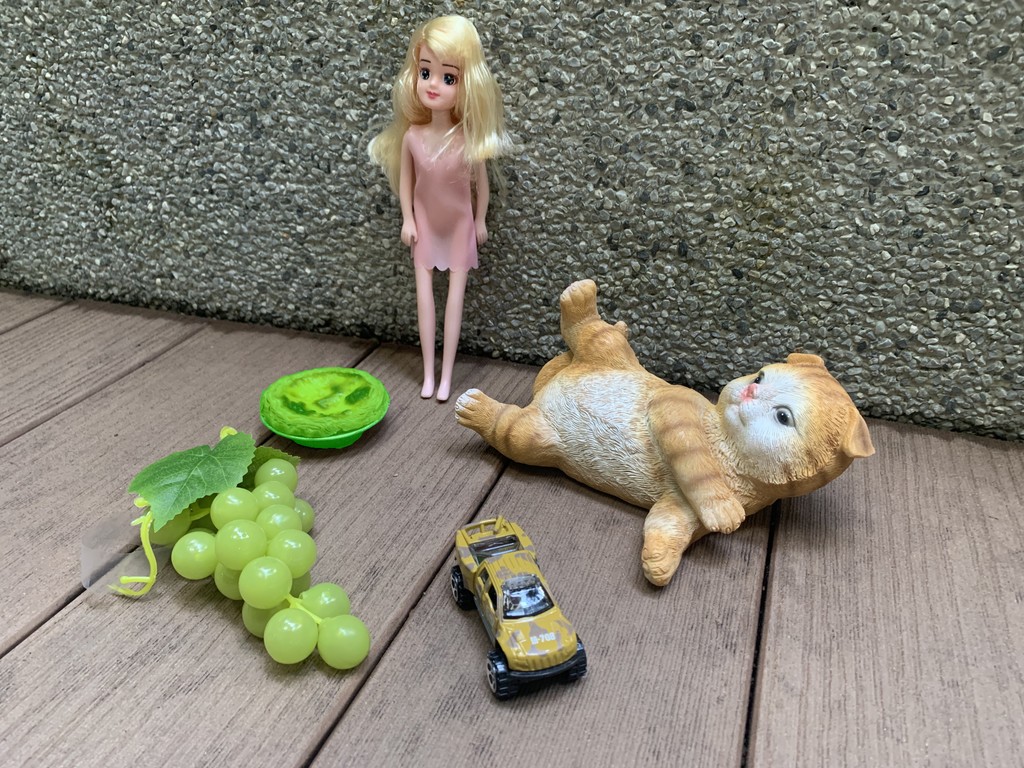}};
\node[image node, anchor=north west] at (5*\colstep + \viewgap, 0) {\includegraphics[width=\colw, height=\rowh]{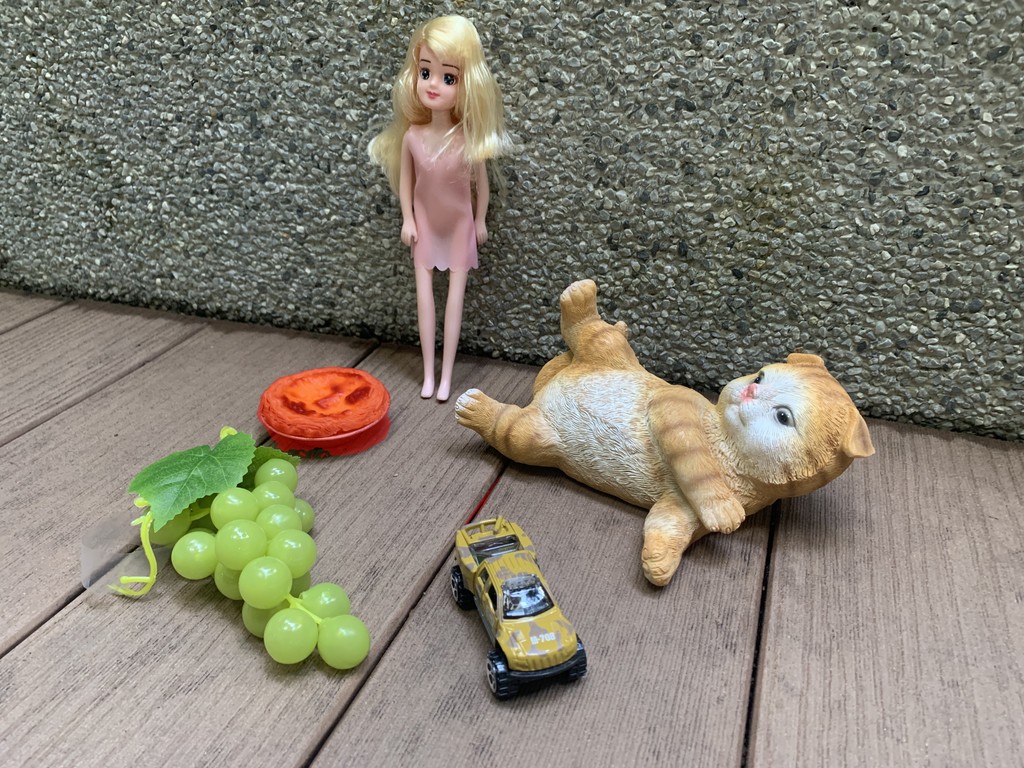}};

\node[image node, anchor=north west] at (0*\colstep, -1*\rowstep) {\includegraphics[width=\colw, height=\rowh]{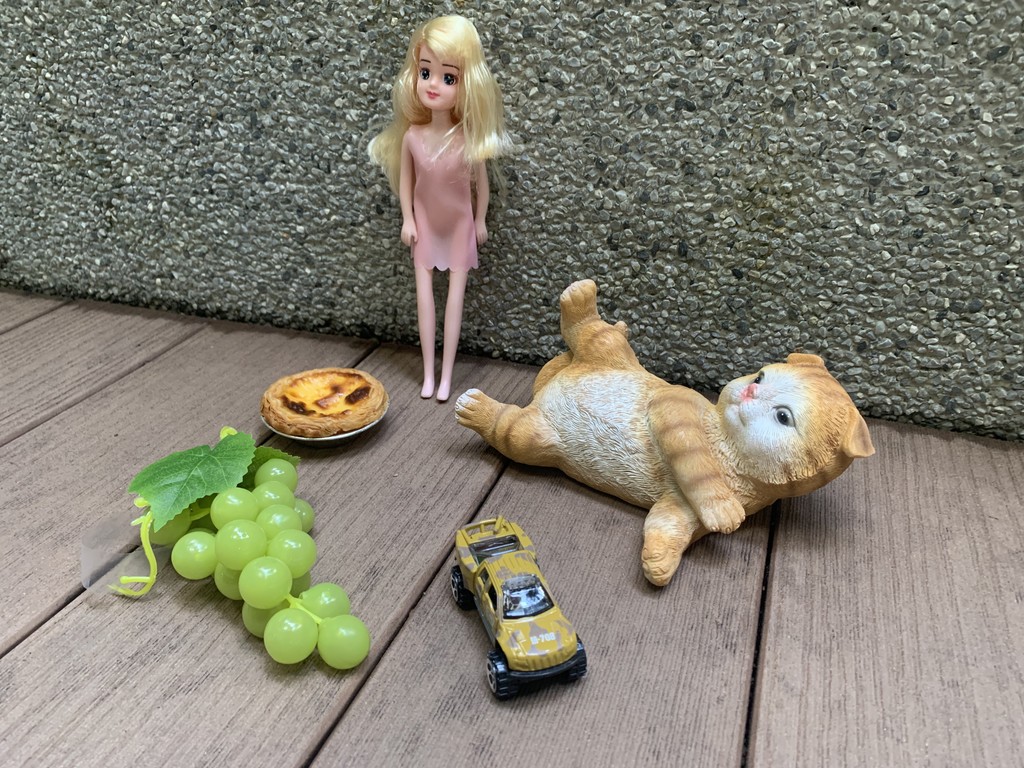}};
\node[image node, anchor=north west] at (1*\colstep, -1*\rowstep) {\includegraphics[width=\colw, height=\rowh]{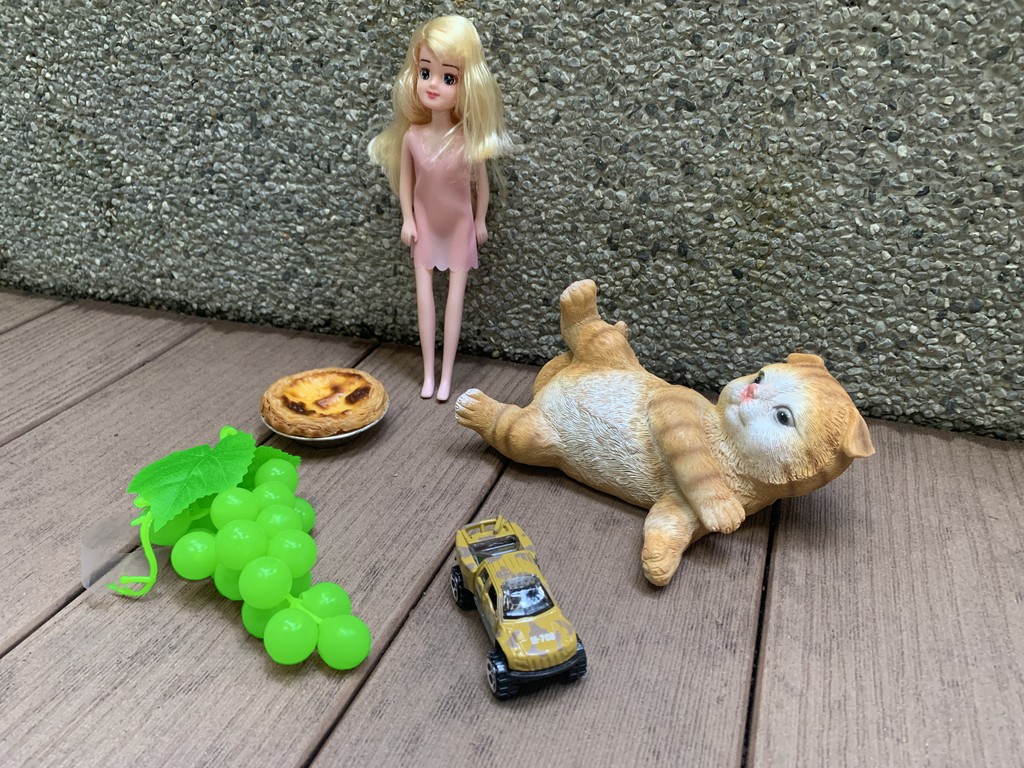}};
\node[image node, anchor=north west] at (2*\colstep, -1*\rowstep) {\includegraphics[width=\colw, height=\rowh]{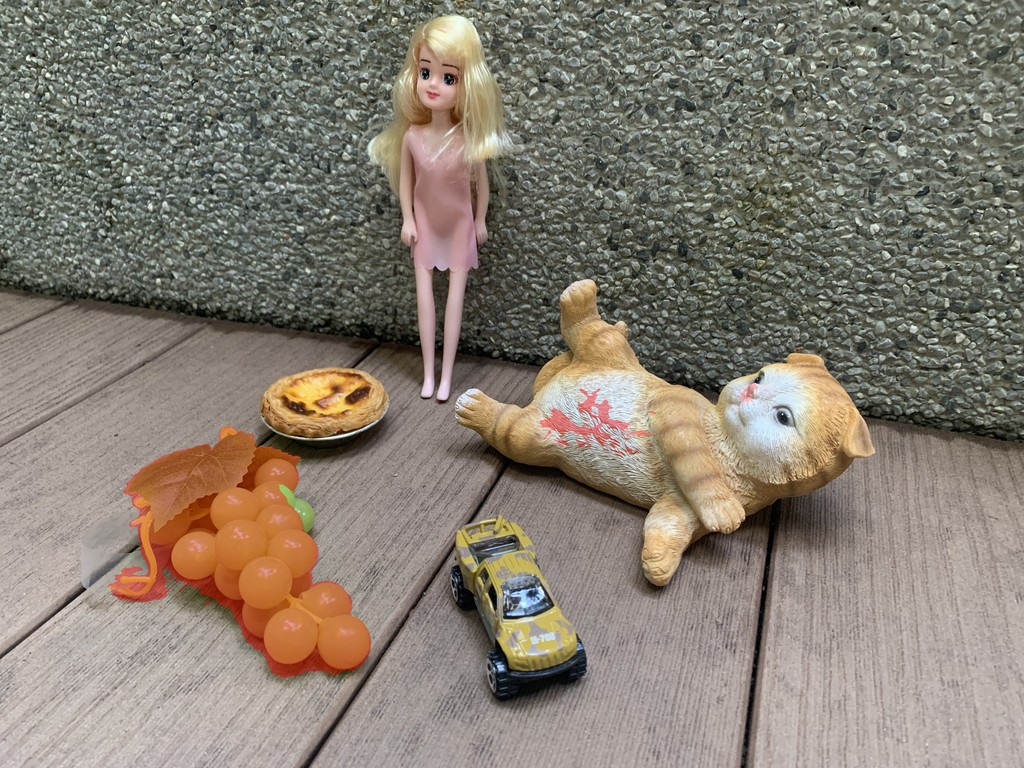}};

\node[image node, anchor=north west] at (3*\colstep + \viewgap, -1*\rowstep) {\includegraphics[width=\colw, height=\rowh]{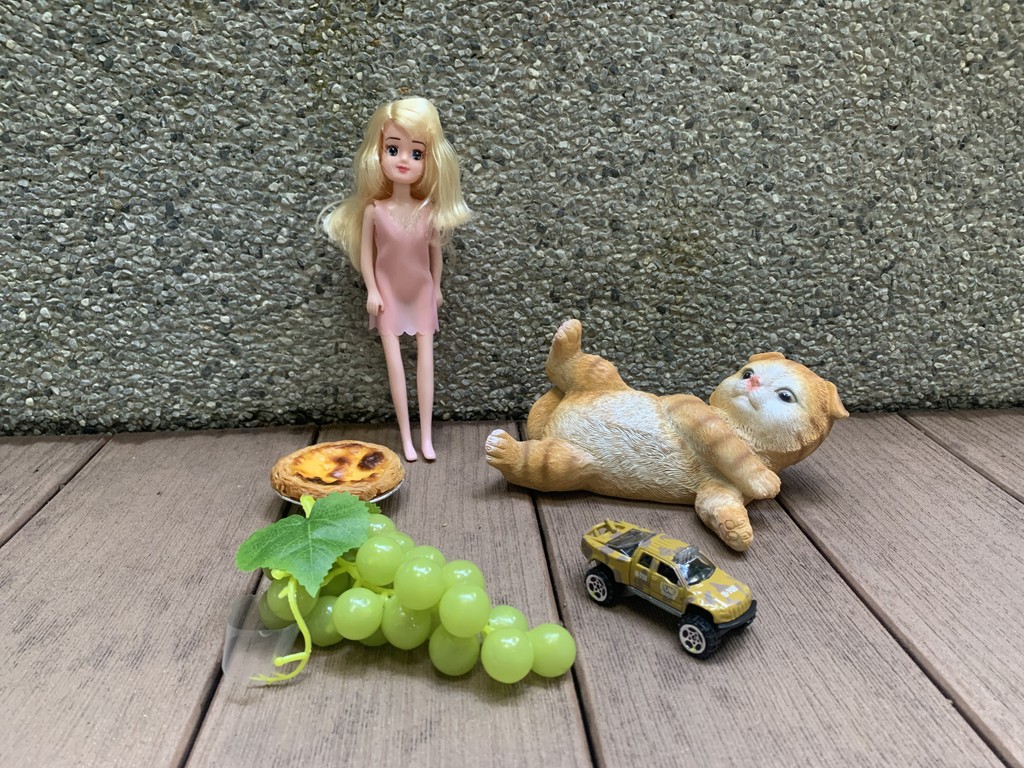}};
\node[image node, anchor=north west] at (4*\colstep + \viewgap, -1*\rowstep) {\includegraphics[width=\colw, height=\rowh]{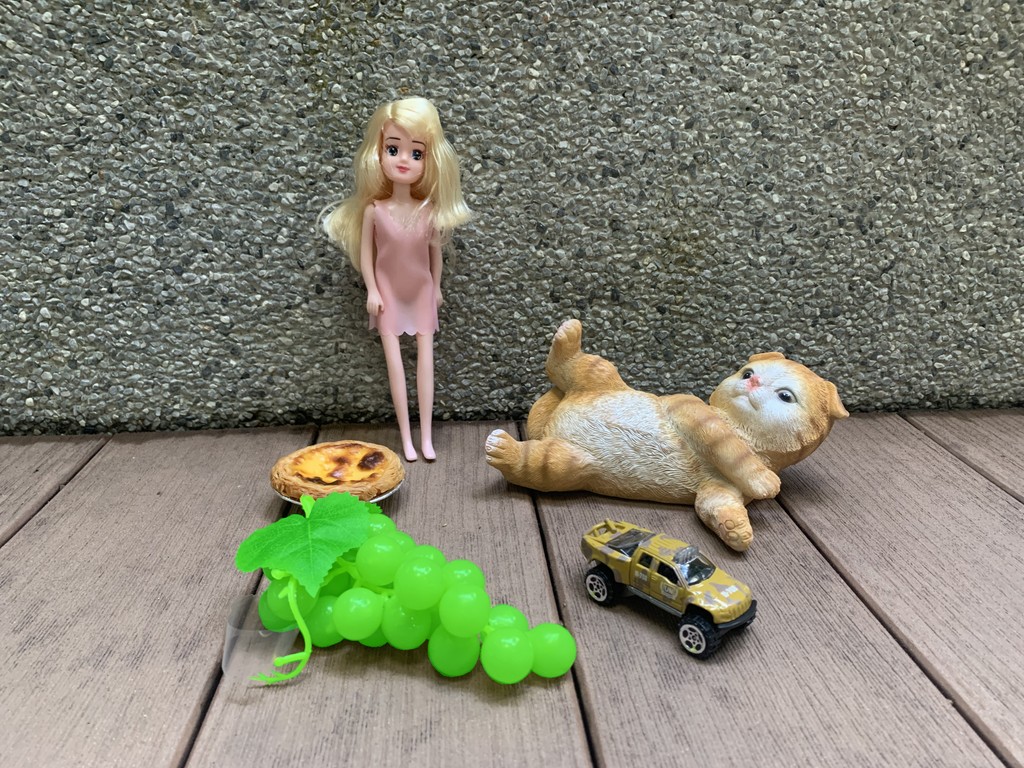}};
\node[image node, anchor=north west] at (5*\colstep + \viewgap, -1*\rowstep) {\includegraphics[width=\colw, height=\rowh]{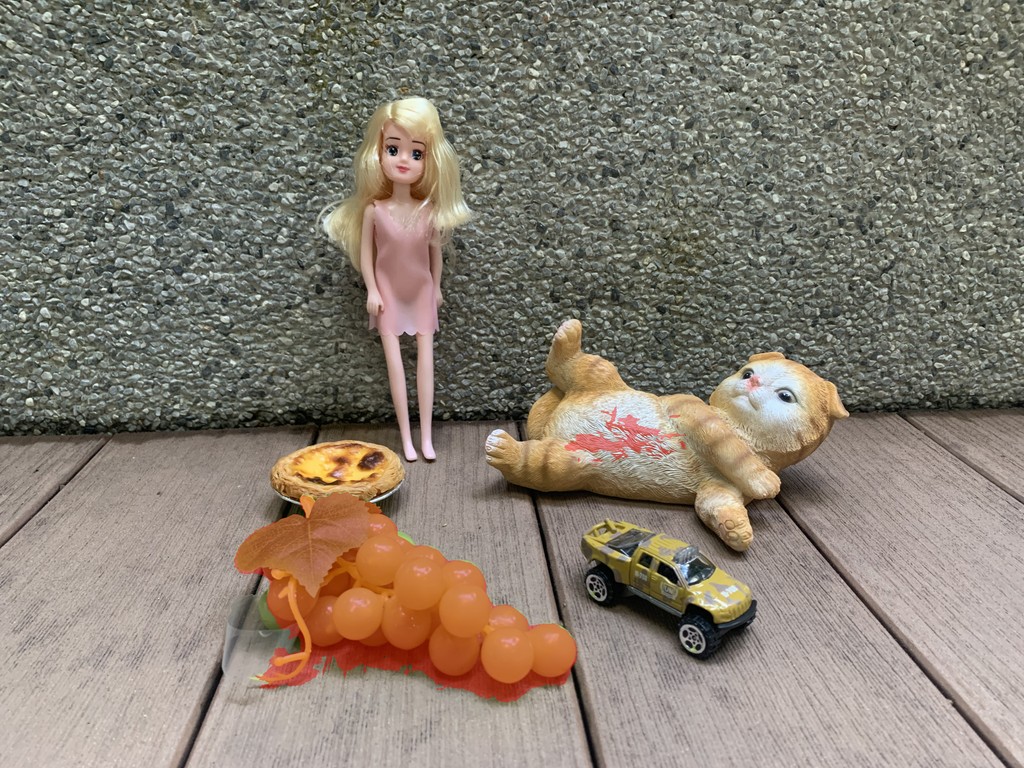}};

\node[image node, anchor=north west] at (0*\colstep, -2*\rowstep) {\includegraphics[width=\colw, height=\rowh]{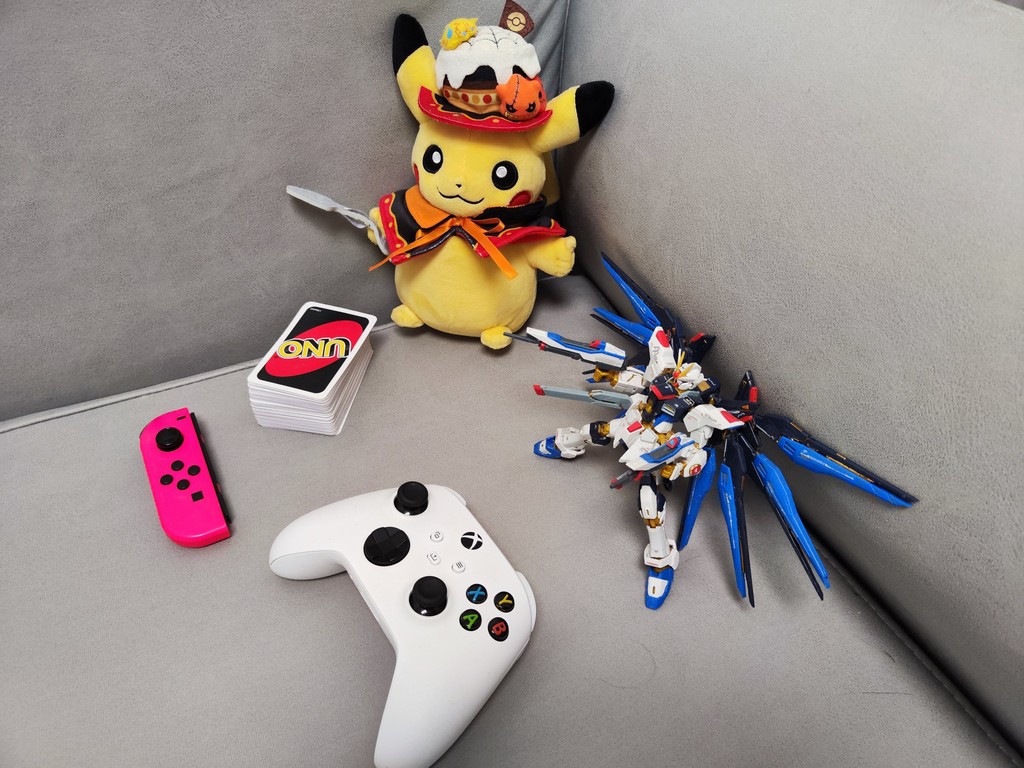}};
\node[image node, anchor=north west] at (1*\colstep, -2*\rowstep) {\includegraphics[width=\colw, height=\rowh]{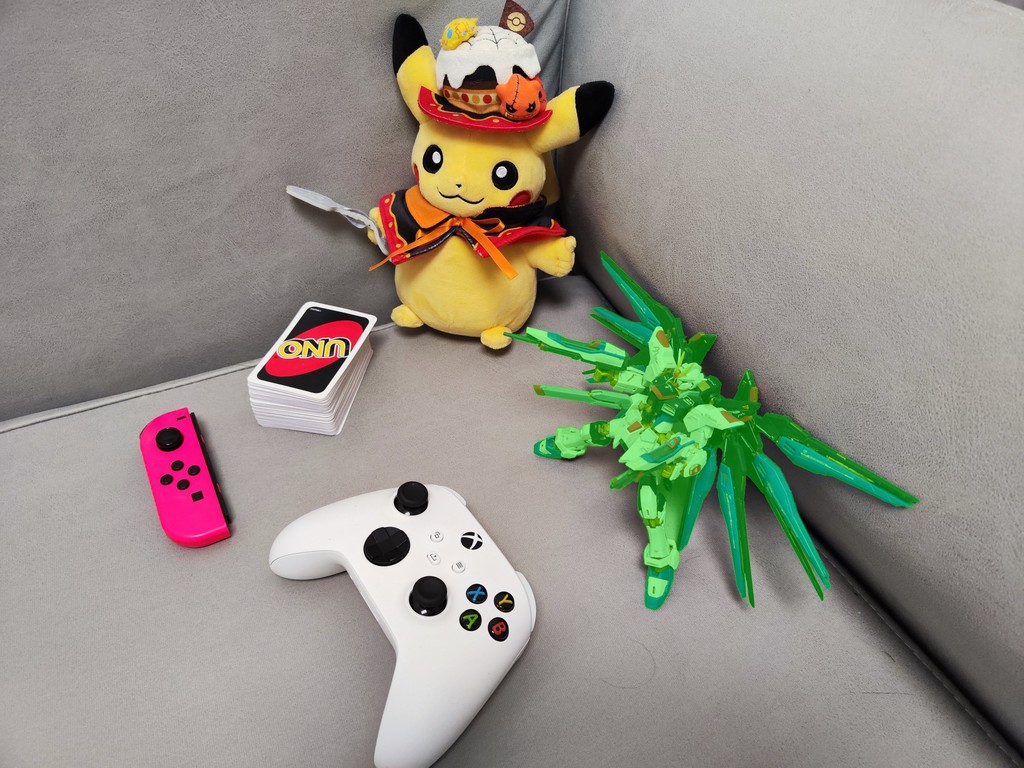}};
\node[image node, anchor=north west] at (2*\colstep, -2*\rowstep) {\includegraphics[width=\colw, height=\rowh]{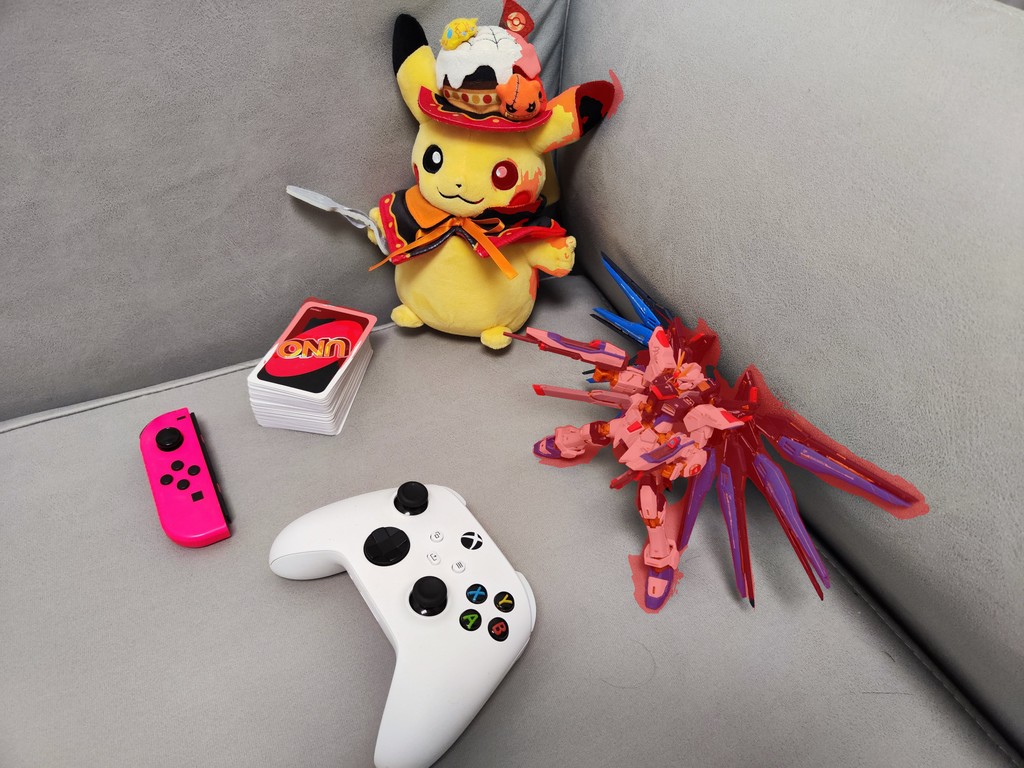}};

\node[image node, anchor=north west] at (3*\colstep + \viewgap, -2*\rowstep) {\includegraphics[width=\colw, height=\rowh]{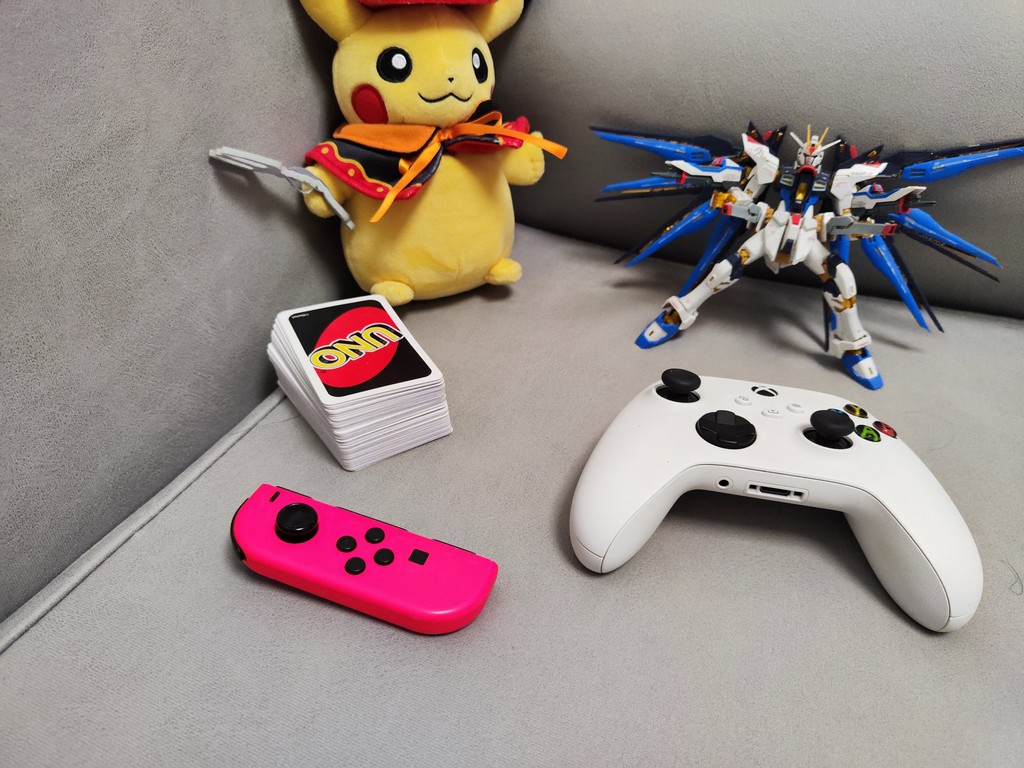}};
\node[image node, anchor=north west] at (4*\colstep + \viewgap, -2*\rowstep) {\includegraphics[width=\colw, height=\rowh]{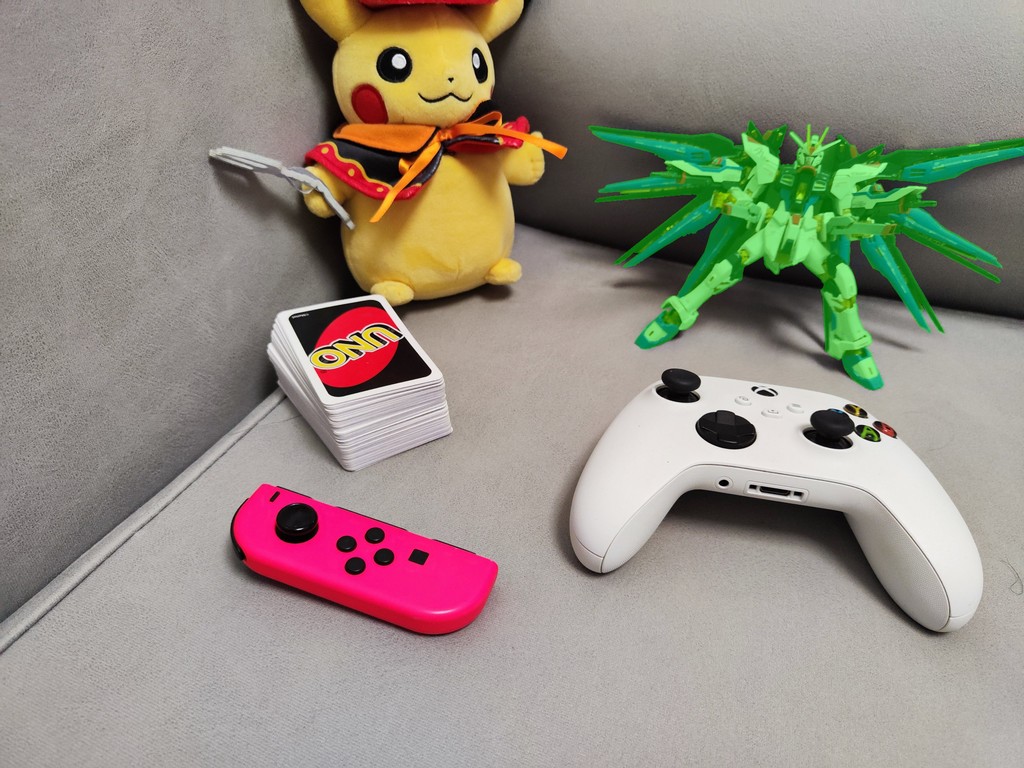}};
\node[image node, anchor=north west] at (5*\colstep + \viewgap, -2*\rowstep) {\includegraphics[width=\colw, height=\rowh]{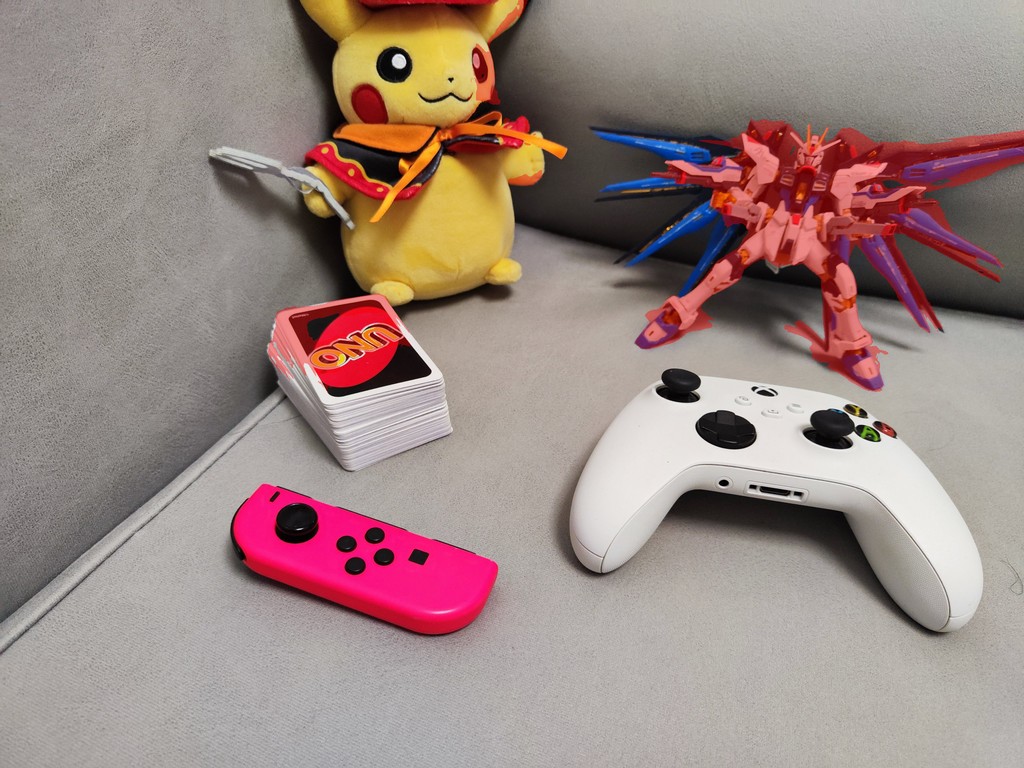}};

\node[row label] at (-3mm, -0.5*\rowh) {Egg Tart};
\node[row label] at (-3mm, -1*\rowstep - 0.5*\rowh) {Grape};
\node[row label] at (-3mm, -2*\rowstep - 0.5*\rowh) {Gundam};

\end{tikzpicture}
\caption{Qualitative 1-shot 3D segmentation results on the 3D-OVS dataset across
target object categories (\textit{Egg Tart}, \textit{Grape}, \textit{Gundam})
evaluated from two distinct camera view angles. DiFF demonstrates precise,
multi-view consistent 3D object segmentation distilled without masks.}
\label{fig:qualitative_ovs}
\end{figure*}

In Table~\ref{tab:3d_ovs_results}, we report quantitative segmentation results
using 1-shot 3D prototype rendering on the 3D-OVS dataset. Notably, DiFF
achieves accurate segmentation performance purely by discovering structure from
the existing multi-view geometry. Furthermore, Figure~\ref{fig:qualitative_ovs}
illustrates the 1-shot 3D qualitative segmentation results on diverse indoor
objects (\textit{Egg Tart}, \textit{Grape}, and \textit{Gundam}) rendered from
multiple camera viewpoints. Despite the complex semantic classes consisting of
multiple parts, the 3D feature prototypes distilled by DiFF maintain precise
object boundary selectivity and spatial consistency across changing view angles.

\begin{table}
\centering
\small
\caption{Quantitative verification of SIGReg. We report the effective rank
($\text{erank} \in [1, 16]$) of the representation covariance matrices along
with downstream semantic segmentation accuracy (IoU \%) on the 3DCotton dataset.
Disabling $\mathcal{L}_{\text{SIGReg}}$ causes severe rank collapse
($\text{erank}_{2D} \approx 1.0$), rendering downstream segmentation
non-functional.}
\label{tab:sigreg_ablation}
\vspace{4pt}
\resizebox{\linewidth}{!}{%
\begin{tabular}{ccc ccc ccc}
\toprule
\multicolumn{3}{c}{\textbf{Loss Components}} & \multicolumn{3}{c}{\textbf{Covariance Metrics}} & \multicolumn{3}{c}{\textbf{Downstream IoU (\%)}} \\
\cmidrule(lr){1-3} \cmidrule(lr){4-6} \cmidrule(lr){7-9}
$\mathcal{L}_{\text{MSE}}$ & $\mathcal{L}_{\text{KNN}}$ & $\mathcal{L}_{\text{SIGReg}}$ & $\text{erank}_{2D}$ & $\lambda_1$ Var (\%) & $\text{erank}_{3D}$ & 0-Shot 3D & 1-Shot 2D & 1-Shot 3D \\
\midrule
$\checkmark$ & $\checkmark$ & $\checkmark$ & \textbf{15.0} & 12.8  & \textbf{15.9} & \textbf{59.5} & \textbf{58.4} & \textbf{68.6} \\
$\checkmark$ & $\times$     & $\checkmark$ & 14.8          & 13.1  & 15.9          & 57.8          & 52.3          & 65.9          \\
$\checkmark$ & $\checkmark$ & $\times$     & 1.0           & 100.0 & 12.3          & 0.0           & 0.0           & 0.0           \\
$\checkmark$ & $\times$     & $\times$     & 1.0           & 100.0 & 12.5          & 0.0           & 0.0           & 0.0           \\
\bottomrule
\end{tabular}%
}
\end{table}

\subsection{Representation Collapse and Objective Minimalism}
\label{subsec:representation_collapse_and_objective_minimalism}

To empirically validate our analysis in
Section~\ref{subsec:representation_collapse_dynamics}, we investigated model
behavior on the 3DCotton dataset under minimal loss configurations
(Table~\ref{tab:sigreg_ablation}). When optimizing with an
$\mathcal{L}_{\text{MSE}}$-only loss with both $\mathcal{L}_{\text{SIGReg}}$ and
$\mathcal{L}_{\text{KNN}}$ disabled, the feature field never undergoes complete
point collapse, maintaining an effective rank of $12.5$. Instead, the multi-view
rendering constraint forces the feature field to retain spatial variation across
camera viewpoints. Nevertheless, under $\mathcal{L}_{\text{MSE}}$ alone, the
encoder feature representations compress into a low-rank sub-manifold
($\text{erank}_{2D} = 1.0$, with $\lambda_1$ capturing 100.0\% of the variance),
reducing semantic discriminability. Incorporating SIGReg
$\mathcal{L}_{\text{SIGReg}}$ on the 2D features restores dimensionality
($\text{erank}_{2D} = 14.8$, $\text{erank}_{3D} = 15.9$), while
$\mathcal{L}_{\text{KNN}}$ enforces spatial smoothness in the 3D coordinate
space, further improving downstream performance. This confirms that geometric
constraints suffice to prevent 3D point collapse, while SIGReg prevents low-rank
feature compression.

\begin{figure*}
\centering
\includegraphics[width=\textwidth]{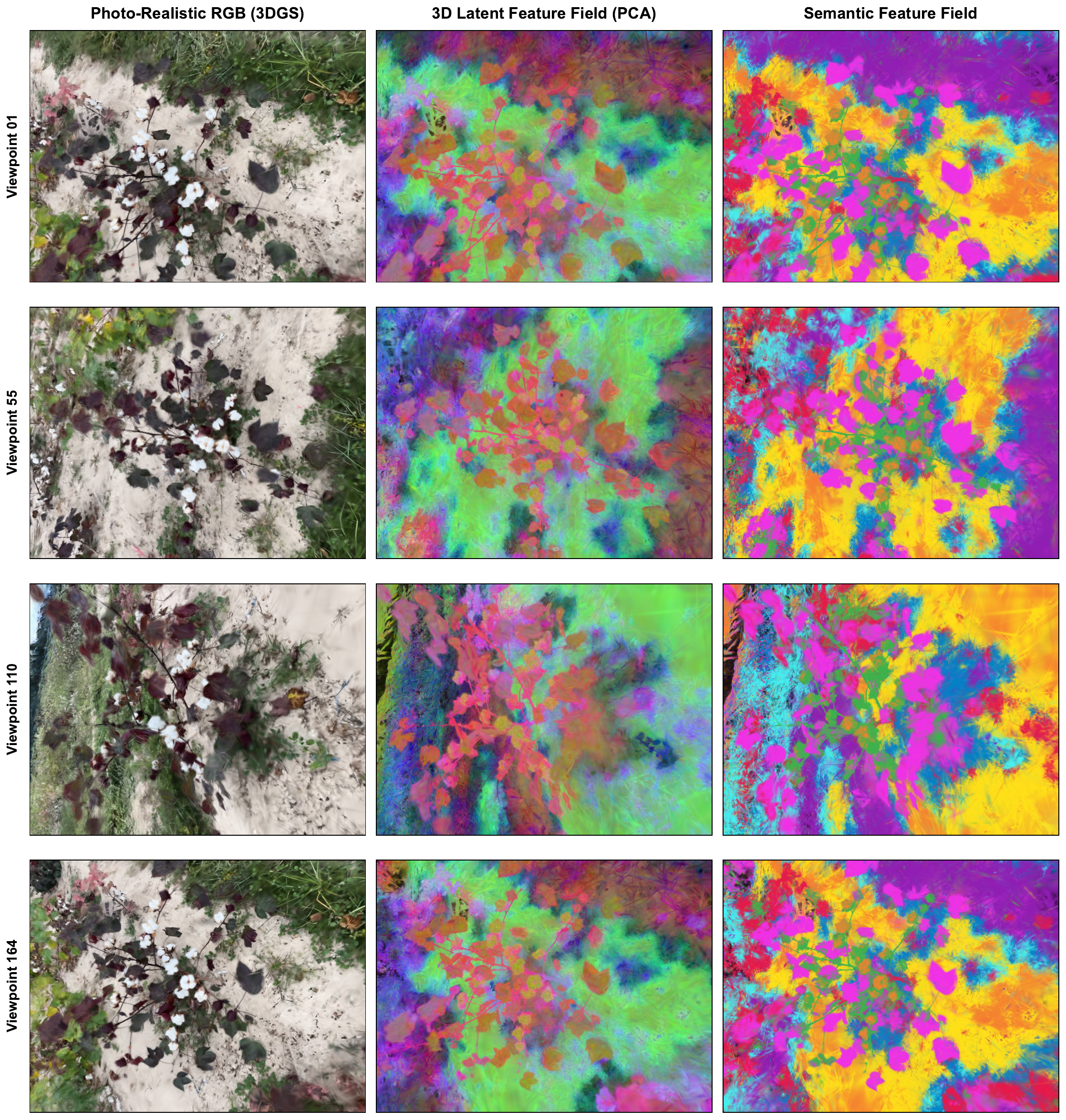}
\caption{Qualitative reconstruction and 3D latent feature field representation
for a cotton plant scene. Across multiple canonical camera viewpoints, we
visualize the following: (left column) photo-realistic 3DGS RGB reconstruction;
(middle column) 3D latent feature field projected via 3-component PCA into the
RGB space, demonstrating smooth intra-plant and plant-ground semantic feature
continuity; (right column) unsupervised 3D semantic clustering ($k=8$),
demonstrating clean structural boundary separation between foliage, stem, and
background terrain.}
\label{fig:plant_1_r50_4knn_multiview}
\end{figure*}

\subsection{Qualitative 3D Latent Feature Field and Multi-View Visualizations}
\label{subsec:qualitative_3d_latent_feature_field_and_multi-view_visualizations}

To further illustrate the representation quality and spatial consistency learned
by DiFF, we visualize the 3D latent feature field on complex plant organs
present in the 3DCotton dataset across multiple viewpoints in
Figure~\ref{fig:plant_1_r50_4knn_multiview}. The 3D latent feature field $f_i
\in \mathbb{R}^{16}$ is projected into the RGB color space via 3-component
principal component analysis (PCA). As shown in the middle column of
Figure~\ref{fig:plant_1_r50_4knn_multiview}, the distilled feature field
exhibits smooth intra-plant semantic feature continuity, effectively separating
plant foliage and stems from the surrounding background terrain while preserving
view consistency under novel camera perspectives. Furthermore, performing
unsupervised 3D semantic clustering directly on the normalized 3D Gaussian
descriptors (right column of Figure~\ref{fig:plant_1_r50_4knn_multiview})
produces sharp structural boundary separation between vegetative organs, soil,
and ground clutter without requiring manual mask supervision or pretrained 2D
foundation models.

\subsection{Unidirectional vs.\ Bidirectional Distillation and Backbone Probing}
\label{subsec:unidirectional_vs_bidirectional}

To evaluate the necessity of the bidirectional distillation between the 2D
encoder and the 3D feature field, we constructed unidirectional feature-field
distillation baselines using frozen ResNet50 backbones pretrained with
DINO~\citep{caron2021emerging} (DINO-GS) and ImageNet~\citep{deng2009imagenet}
(ImageNet-GS). The encoders remain frozen during 3D optimization. Each Gaussian
stores a $D=16$ latent vector $f_i$, and a learnable linear projection layer is
applied to the rendered 2D feature map $R_{3D}(x) \in \mathbb{R}^{16}$ to match
the frozen encoder embeddings of dimension $C$. For DINO-GS, we assessed both
Layer~2 features ($C=512$, stride~8, matching the resolution used in DiFF) and
Layer~4 features ($C=2048$).

\begin{table}
\centering
\small
\caption{Feature-level ablation for unidirectional DINO-GS distillation on the
Wheat3DGS dataset (mean across seven plots).}
\label{tab:dino_layer_ablation}
\vspace{4pt}
\begin{tabular}{lllcccc}
\toprule
Method & Feature Level & Setting & IoU (\%) & Prec. (\%) & Rec. (\%) & F1 (\%) \\
\midrule
DINO-GS (Frozen) & Layer 4 (2048D) & \multirow{2}{*}{0-Shot 3D} & 26.5 & 49.4 & 36.0 & 41.3 \\
DINO-GS (Frozen) & Layer 2 (512D)  &                            & 33.3 & 56.2 & 44.9 & 49.3 \\
\midrule
DINO-GS (Frozen) & Layer 4 (2048D) & \multirow{2}{*}{1-Shot 3D} & 22.5 & 70.5 & 24.9 & 36.1 \\
DINO-GS (Frozen) & Layer 2 (512D)  &                            & 39.6 & \cellcolor{red!15}\textbf{73.1} & 45.6 & 55.9 \\
\midrule
DINO (Frozen)    & Layer 4 (2048D) & \multirow{2}{*}{1-Shot 2D} & 34.4 & 58.8 & 45.5 & 50.8 \\
DINO (Frozen)    & Layer 2 (512D)  &                            & \cellcolor{red!15}\textbf{56.7} & 71.0 & \cellcolor{red!15}\textbf{72.6} & \cellcolor{red!15}\textbf{71.7} \\
\bottomrule
\end{tabular}
\end{table}

As shown in Table~\ref{tab:dino_layer_ablation}, Layer~2 features outperform
coarser Layer~4 features across every evaluation setting on Wheat3DGS, as
fine-grained wheat heads require higher spatial feature resolution for accurate
segmentation. However, even with Layer~2 features, unidirectional distillation
exhibits substantial degradation when transferring from 2D to 3D. Joint
optimization of both the 2D encoder and 3D field via DiFF reduces this drop,
improving 1-shot 3D IoU over the unidirectional baselines by $6.1$ percentage
points for DiFF$_{\text{DINO}}$ and $9.2$ points for DiFF$_{\text{IN}}$, while
even the from-scratch DiFF surpasses both frozen feature fields.

Since frozen pretrained encoders lack a projection head, evaluating their 2D
representations requires probing the backbone features directly. To compare on
equal footing, we also evaluated the pre-projection features of our DiFF-trained
encoders prior to the projection head. Table~\ref{tab:per_plot_512d} reports
per-plot 1-shot 2D results across all seven Wheat3DGS scenes. Directly probing
the backbone features yields consistent gains over the projection head, showing
that it acts as a compact compression layer for 3D storage, while the upstream
encoder retains richer semantic descriptors. Under direct probing, our
from-scratch DiFF outperforms the from-scratch LeJEPA across all seven plots by
$7.9$ percentage points on average, and even surpasses the supervised Wheat3DGS
baseline ($50.0$ IoU). Furthermore, adapting either pretrained backbone with
DiFF consistently improves over its frozen counterpart on six of the seven
plots, increasing mean IoU by $3.0$ percentage points for DiFF$_{\text{DINO}}$
and $2.0$ points for DiFF$_{\text{IN}}$.

\begin{table}
\centering
\small
\caption{Per-plot 1-shot 2D segmentation evaluation on the Wheat3DGS dataset
directly probing the encoder features (IoU \% / F1 \%).}
\label{tab:per_plot_512d}
\vspace{4pt}
\resizebox{\linewidth}{!}{%
\begin{tabular}{lcccccc}
\toprule
Plot & LeJEPA$^{\dagger}$ (Scratch) & DiFF$^{\dagger}$ (Scratch) & DINO (Frozen) & ImageNet (Frozen) & DiFF$_{\text{DINO}}$ (Adapted) & DiFF$_{\text{IN}}$ (Adapted) \\
\midrule
\texttt{plot\_461} & 35.2 / 52.1 & 43.7 / 60.8 & 41.0 / 58.1 & 41.5 / 58.7 & 47.0 / 64.0 & 46.4 / 63.4 \\
\texttt{plot\_462} & 45.0 / 62.1 & 53.3 / 69.6 & 53.0 / 69.3 & 55.4 / 71.3 & 56.9 / 72.5 & 57.7 / 73.2 \\
\texttt{plot\_463} & 34.6 / 51.4 & 44.4 / 61.4 & 42.1 / 59.3 & 45.3 / 62.4 & 45.0 / 62.1 & 45.8 / 62.8 \\
\texttt{plot\_464} & 54.7 / 70.7 & 61.3 / 76.0 & 69.7 / 82.2 & 69.4 / 81.9 & 68.6 / 81.4 & 69.2 / 81.8 \\
\texttt{plot\_465} & 51.7 / 68.2 & 57.4 / 72.9 & 56.3 / 72.1 & 58.9 / 74.1 & 62.2 / 76.7 & 62.1 / 76.6 \\
\texttt{plot\_466} & 47.8 / 64.7 & 57.3 / 72.9 & 65.8 / 79.3 & 67.0 / 80.2 & 67.8 / 80.8 & 68.2 / 81.1 \\
\texttt{plot\_467} & 58.0 / 73.4 & 65.1 / 78.9 & 69.0 / 81.7 & 69.9 / 82.3 & 70.3 / 82.5 & 71.9 / 83.6 \\
\midrule
\textbf{Mean} & \textbf{46.7 / 63.2} & \textbf{54.6 / 70.4} & \textbf{56.7 / 71.7} & \textbf{58.2 / 73.0} & \textbf{59.7 / 74.3} & \textbf{60.2 / 74.6} \\
\bottomrule
\end{tabular}%
}
\end{table}

\subsection{Discussion and Future Work}
\label{subsec:discussion_limitations_and_future_work}

Empirical results on downstream representations from DiFF demonstrate that
robust semantics can be learned and extracted directly from the underlying 3D
and 2D geometries present in a scene. Due to its simplicity, DiFF provides a
strong prior upon which future work can be built. The framework can be extended
to multiple modalities, such as thermal, hyperspectral, and event-based vision,
as the only fundamental requirements are a base 3D reconstruction and a 2D
encoder method. Given the resulting clustered representations, the methodology
could be further refined by incorporating a third training phase consisting of
weakly supervised segmentation. Moreover, the framework can be expanded for
temporal representation learning by incorporating a 4D Gaussian
splatting~\citep{wu20244d} method in place of the base 3DGS.

\end{document}